\RequirePackage{fix-cm}
\documentclass[11pt,a4paper]{article}
\usepackage[T1]{fontenc}
\usepackage[margin=0.75in,headheight=14pt,headsep=14pt]{geometry}
\usepackage{max-style}
\usepackage{crimson}
\usepackage[cochineal]{newtxmath}
\usepackage{fancyhdr}

\usepackage{amsmath,amssymb,amsthm}
\usepackage{natbib}
\usepackage{xfrac}

\theoremstyle{definition}
\newtheorem{definition}{Definition}[section]
\newtheorem{assumption}[definition]{Assumption}

\theoremstyle{plain}
\newtheorem{theorem}[definition]{Theorem}
\newtheorem{lemma}[definition]{Lemma}
\newtheorem{proposition}[definition]{Proposition}
\newtheorem{corollary}[definition]{Corollary}
\theoremstyle{definition}
\newtheorem{example}[definition]{Example}

\newcommand{\cA}{\mathcal{A}}
\newcommand{\cB}{\mathcal{B}}

\usetikzlibrary{arrows.meta}

\DeclareMathOperator{\bern}{Bern}

\hypersetup{hidelinks,pdftitle={Efficient Prover--Estimator Debate via Signed Level-Set Optimization},pdfauthor={Max Springer and Ernest van Wijland}}
\setlist[enumerate]{leftmargin=*,itemsep=0.25em,topsep=0.3em}
\renewcommand{\headrulewidth}{0.4pt}
\title{Efficient Prover--Estimator Debate}
\author{Max Springer\\\small Princeton University\\\small\href{mailto:maxspringer@princeton.edu}{\nolinkurl{maxspringer@princeton.edu}}\and
Ernest van Wijland\\\small Universit\'e Paris Cit\'e\\\small\href{mailto:ernest.vanwijland@irif.fr}{\nolinkurl{ernest.vanwijland@irif.fr}}}
\date{}
\begin{document}
\maketitle
\begin{abstract}
Prover--estimator debate replaces the search for a false step in a recursive argument with probabilistic forecasts that a prover can challenge. Existing soundness guarantees establish the existence of estimators through updates that require unavailable reference answers, with circuit-size bounds exponential in the branching width. We give an executable construction under separate semantic and computational assumptions. When a decomposition cannot change its parent's meaning in a direction that benefits the prover's complaint, construction reduces to approximate linear optimization over the gate-output class favorable to the estimator. Our randomized compiler uses resettable access to one fixed prover and simulated debate scores, never hidden reference answers. It returns a deterministic sound response with polynomial construction and evaluation costs and reports supported on at most $w+2$ outcomes for width $w$. Binary-encoded weighted thresholds admit the required optimization. Conversely, without the semantic restriction, a uniform compiler for a promised class of instances would yield randomized polynomial-time algorithms for every polynomial-time verifiable total search relation, even with projection or constant gates and a small zero-score estimator. Efficient local optimization therefore does not, by itself, make estimator construction tractable.

\end{abstract}
\section{Introduction}
A judge may be able to check individual steps of an argument without being able to reconstruct the argument as a whole. Recursive debate uses this distinction to make a large verification task manageable~\citep{irving2018debate}. One agent decomposes a claim into simpler subclaims; its opponent chooses one to challenge. The debate follows a single path until it reaches a claim the judge can check directly.

The difficulty is choosing that path. A false parent claim must leave a defect among its children if the decomposition is faithful, but finding the defect can require substantial computation. For example, checking a single transition in a program execution may be easy, while locating the first incorrect intermediate state may require reconstructing most of the execution. A dishonest agent can exploit this gap by hiding an error among plausible subclaims. This is the obfuscated-arguments problem~\citep{barnes2020debate}.

\begin{figure}[t]
\centering
\pgfmathsetlengthmacro{\figunit}{\linewidth/13}
\begin{tikzpicture}[
 x=\figunit,y=1cm,font=\footnotesize,
 state/.style={draw=figuregray,rounded corners=1pt,align=center,inner sep=4pt},
 flow/.style={-{Latex[length=1.6mm]},draw=figuregreen,thick},
 context/.style={-{Latex[length=1.4mm]},draw=figuregray},
 note/.style={align=center,text=figuregray}
]
\node[font=\small\bfseries] at (1.6,0.78) {Recursive challenge};
\node[state] (root) at (1.6,0) {Parent claim};
\node[state] (one) at (0.65,-0.95) {Child 1};
\node[state] (two) at (2.6,-0.95) {Child 2};
\draw[context] (root)--(one);
\draw[context] (root)--(two);
\node[note,text width=.25\linewidth] at (1.6,-1.85) {The opponent must find\\a false child.};
\draw[figurelight] (3.75,0.98)--(3.75,-3.2);
\node[font=\small\bfseries] at (8.45,0.78) {Prover--estimator debate: one possible path};
\node[state] (all) at (6.5,0) {All four tests pass\\forecast $5/8$};
\node[state] (pair) at (6.5,-1.2) {Tests 3 and 4 pass\\inherited forecast $6/8$};
\node[state] (leaf) at (6.5,-2.4) {Test 4 passes\\inherited forecast $5/8$};
\draw[flow] (all)--(pair);
\draw[flow] (pair)--(leaf);
\draw[figuregray!45,densely dotted] (6.65,-0.55)--(8.85,-0.55);
\node[align=left,anchor=west] at (9,-0.55) {Joint report over pairs\\Sample $(1,0)$; follow pair 2};
\draw[figuregray!45,densely dotted] (6.65,-1.65)--(8.85,-1.65);
\node[align=left,anchor=west] at (9,-1.65) {Joint report over tests\\Sample $(1,0)$; follow test 4};
\node[anchor=west,text=figurered] (check) at (9,-2.55) {Trusted check: $0$ (fail)};
\draw[context] (leaf.east)--(check.west);
\node[text=figuregreen!75!black,align=center] at (8.45,-3.15) {The next forecast is the marginal, not the sampled $0$.};
\end{tikzpicture}
\caption{Who finds the next challenge? Recursive challenge requires the opponent to locate a false subclaim. In prover--estimator debate, the estimator reports a joint forecast and the prover selects a child after a trusted sample. The numerical example follows the second child twice: its sampled bit is zero, but its inherited forecast remains the report's unconditional marginal. The prover declares overestimation before each report.}
\label{fig:intro-obfuscation}
\end{figure}
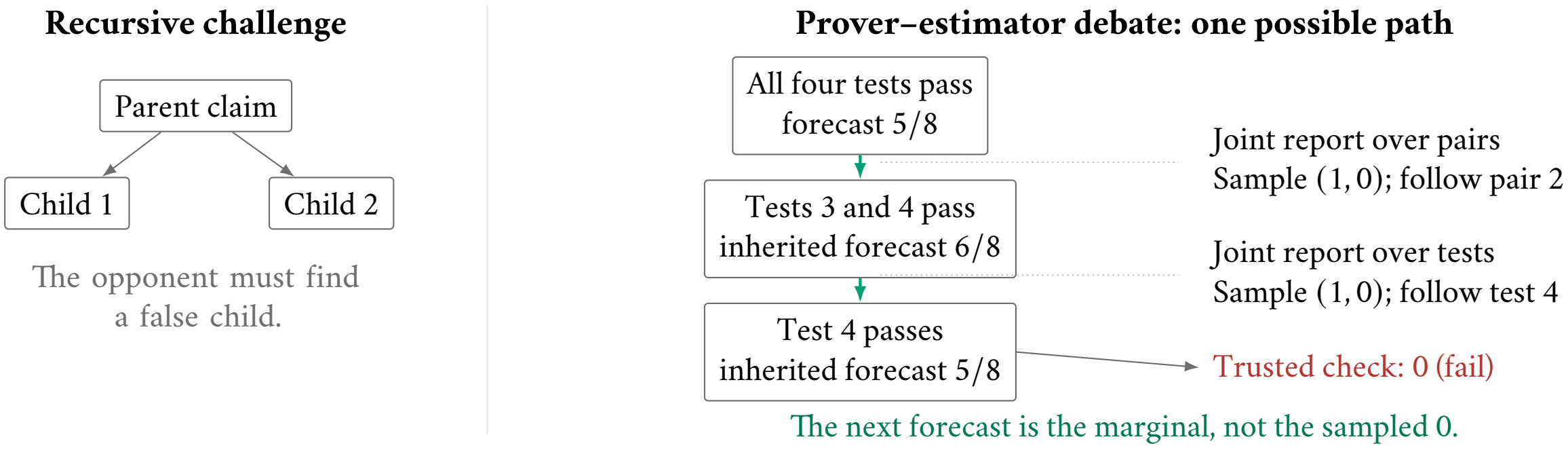

Prover--estimator debate changes the opponent's task~\citep{browncohen2026debate}. The prover supplies a decomposition and declares whether the current forecast is too high or too low. The estimator reports a joint distribution over the children's answers. A trusted verifier draws a sample, after which the prover chooses a child to pursue. That child inherits its marginal probability under the report. The estimator therefore supplies forecasts the prover can challenge, rather than searching for a false child itself. Figure~\ref{fig:intro-obfuscation} illustrates this distinction.

\paragraph{From existence to construction.}
\citet{browncohen2026debate} prove that suitable estimators exist. Their online-gradient argument uses true answers to the submitted subclaims, which are unavailable to the estimator, and their circuit-size bound is exponential in the branching width. We study when a sound response to a fixed prover can instead be constructed using its accessible interfaces and simulated debate scores.

Our main result gives such a construction under two assumptions. The first is semantic: a submitted decomposition cannot change its parent's reference answer in a direction that rewards the prover's announced complaint. The second is computational: one can approximately optimize linear costs over the gate-output class favorable to the estimator. We call this \emph{signed level-set optimization}. The announced sign permits this one-sided relaxation of the full-graph optimization problem. The resulting compiler uses resettable access to the prover and never queries hidden reference answers. Construction and evaluation are polynomial in the public parameters and inverse raw-score slack; each report has at most $w+2$ atoms, where $w$ is the branching width.

Binary-encoded weighted thresholds satisfy the optimization requirement. With the separate assumptions of a stable honest decomposition and efficient honest routines, soundness also yields a conditional equilibrium-correctness guarantee. The accuracy cost retains the reward discount's $\rho^{d+1}$ dependence on depth, so polynomial width dependence does not remove the exponential depth cost when $\rho > 1$.

Finally, we show why local optimization cannot suffice by itself. Without the semantic restriction, constructing estimators for a promised class of instances would solve every polynomial-time verifiable total search problem in randomized polynomial time. This holds even for projection and constant gates, and even when a small zero-score estimator exists. The obstruction is finding an estimator, rather than representing one.

\begin{example}[Two rounds]
Suppose the root claim is that four unit tests all pass, with actual outcomes $(1,1,1,0)$. The estimator assigns the root probability $5/8$. The prover declares this too high and splits the tests into pairs, joined by AND. In the order $(1,1),(1,0),(0,1),(0,0)$, let the joint report assign probabilities $(5,2,1,0)/8$. Its marginals are $7/8$ and $6/8$. After a trusted draw $(1,0)$, the prover follows the second pair, which inherits $6/8$. It again declares overestimation and separates the two tests. A report $(4,2,1,1)/8$ gives marginals $6/8$ and $5/8$. If the draw is again $(1,0)$ and the prover follows the fourth test, that test inherits $5/8$. The prover declares overestimation at the terminal round, and the check returns zero. With no discounting, the two internal rewards and terminal reward are $5/8$, $6/8$, and $5/8$. These reports illustrate the move order, not the output of our compiler; the initialization reward is separate.
\end{example}

\section{Related work}
\paragraph{Debate.}
\citet{irving2018debate} proposed debate as a way to supervise agents on tasks a judge cannot solve directly. \citet{browncohen2024doubly} give protocols with polynomial honest simulation cost even against dishonest strategies allowed exponentially many simulation steps. Prover--estimator debate replaces false-child search with probabilistic prediction~\citep{browncohen2026debate}. Its estimator existence proof uses an online-gradient construction requiring true submitted-child answers (Appendix~A), and Theorem~6.1 gives a circuit-size bound exponential in the width. We retain its move order and recursive rewards while asking for a uniform, executable construction under explicit semantic and optimization assumptions (Table~\ref{tab:comparison}). Its stability condition is related to fractional block sensitivity~\citep[Observation~A.7]{browncohen2026debate}; see also~\citet{kulkarni2016fractional}.

\paragraph{Prediction and optimization.}
Outcome indistinguishability studies predictions that cannot be distinguished from reference outcomes by a specified class of tests~\citep{dwork2021outcome,dwork2022beyond}. Generalized multicalibration similarly uses tests that can depend on the current prediction~\citep{deng2023happymap}. Here the tests arise from prover continuations. The construction must handle dependence on the full serialized report, realize each report as a sparse distribution, and pass a marginal of that same distribution to the next round. We combine projection-free optimization~\citep{frank1956algorithm,jaggi2013revisiting} with an online-potential argument~\citep{zinkevich2003online,hazan2016oco}, proving the finite-precision guarantees needed for these requirements. The threshold oracle uses cost scaling, following the knapsack-approximation approach of~\citet{ibarra1975fast,lawler1979fast}, while preserving feasibility exactly.

\paragraph{Total search.}
\citet{megiddo1991total} study polynomially verifiable search problems in which a solution always exists. Our lower bound turns an efficient estimator compiler into a witness finder for any such relation. The contextual gates remain elementary; the difficulty enters through the refinements the prover can submit. This does not place the compiler problem itself in $\mathsf{TFNP}$.

\begin{table}[t]
\centering
\small
\renewcommand{\arraystretch}{1.12}
\caption{From existence to construction. The polynomial guarantees require the semantic and optimization assumptions stated in this paper.}
\begin{tabular}{@{}>{\raggedright\arraybackslash}p{.19\linewidth}
                    >{\raggedright\arraybackslash}p{.34\linewidth}
                    >{\raggedright\arraybackslash}p{.40\linewidth}@{}}
\toprule
& \citet{browncohen2026debate} & This work \\
\midrule
Estimator & Existence update using reference answers & Compiler using resettable prover access, signed optimization, and simulated scores \\
Width & Exponential circuit-size upper bound & Polynomial construction and evaluation \\
Reports & Distribution over $2^w$ outcomes & At most $w+2$ dyadic atoms \\
Semantics & Parent and terminal relations used in soundness proof & Explicit signed condition; hardness for permissive refinements \\
\bottomrule
\end{tabular}
\label{tab:comparison}
\end{table}

\section{Model}
\label{sec:preliminaries}

A recursive proof system specifies which decompositions are legal. The debate specifies how the prover and estimator are rewarded. We keep these notions separate: a legal decomposition need not preserve its parent's reference answer.

\subsection{Queries and decompositions}
\begin{definition}[Prover--Estimator Instance]
\label{def:ped-instance}
A prover--estimator instance consists of a Boolean language $L$, an input
distribution $\mu$, a depth $d\geq1$, a width $w\geq1$, a discount parameter
$\rho\geq1$, a polynomial-time decomposition machine $M_{\mathrm{dec}}$, and a
Boolean terminal oracle $\mathcal O$.  A level-$k$ query $q$, for $k>0$, may be
refined into $w$ level-$(k-1)$ queries.  At a particular occurrence of $q$, the
prover submits
\begin{equation*}
\operatorname{child}(q)
 :=\bigl(\operatorname{child}_1(q),\ldots,
         \operatorname{child}_w(q)\bigr).
\end{equation*}
For proposed child answers $z\in\{0,1\}^w$, the resulting contextual gate is
\begin{equation*}
M_q(z):=M_{\mathrm{dec}}
  \bigl(x,\operatorname{child}(q),z\bigr)\in\{0,1\}.
\end{equation*}
The root query is $x$.  A level-zero query specifies a set $S$ of bits in an
implicit proof, and is evaluated as $\mathcal O(\omega_S)$.
\end{definition}

The notation $\operatorname{child}_i(q)$ is transcript-local: it denotes the
$i$th child submitted at this occurrence of $q$, not a canonical child of the
encoded query.  Query levels, types, and all public gate data are included in
their encodings.

The prover $A$ and estimator $B$ are deterministic strategies. 
Besides its interactive messages, a prover $A$ exposes a context-free proof-bit interface $\omega^A(x)_j:=A(x,j)$.
These tagged calls receive no debate transcript, so they define one implicit proof string for each input.  
This provides consistency across calls, not correctness relative to the reference semantics introduced below.
Estimator reports are canonical sparse dyadic distributions and hence the verifier can sample from them and compute their marginals exactly.

\subsection{The debate}
The reward discount factor is $\rho^{-1}$.
The recursive state is a pair $(q,a)$, where $q$ is the current query and $a\in[0,1]$ is the estimate inherited from the previous round. 
For a report $\pi\in\Delta(\{0,1\}^w)$, write $m_i(\pi):=\Pr_{Z\sim\pi}[Z_i=1]$.

\begin{definition}[Prover--Estimator Debate]
\label{def:main-ped-protocol}
On input $x$, the interaction is as follows.
\begin{enumerate}[leftmargin=*,label=(\roman*)]
\item \emph{Initialization.} The prover announces $A(x)\in\{0,1\}$ and the
estimator reports $a=B(x)$.  A trusted sample
$Z^{\mathrm{init}}\sim\bern(a)$ gives the prover reward
$r_{\mathrm{init}}=\rho^{-(d+1)}\mathbf1\{Z^{\mathrm{init}}=A(x)\}$.  The recursive
state begins at $(q,a)=(x,a)$.
\item \emph{Internal round $k=d,\ldots,1$.} At state $(q,a)$, the prover first
announces a sign $\alpha\in\{-1,0,1\}$ and a refinement
$\operatorname{child}(q)$.  The estimator reports $\pi$, the verifier samples
$Z\sim\pi$, and the prover receives
\begin{equation*}
r_k=\rho^{-k}\alpha\bigl(M_q(Z)-a\bigr).
\end{equation*}
After seeing $Z$, the prover chooses $i\in[w]$, and the next state is
$(\operatorname{child}_i(q),m_i(\pi))$.
\item \emph{Terminal round.} If the terminal state is $(q,a)$ and $q$
specifies $S$, the prover announces $\alpha_0\in\{-1,0,1\}$ before the oracle call and
receives
$r_0=\alpha_0\bigl(\mathcal O(\omega^A(x)_S)-a\bigr)$.
\end{enumerate}
The raw score and normalized payoff are defined to be
\begin{equation*}
R:=r_{\mathrm{init}}+\sum_{k=0}^d r_k,
\qquad
H_{\rho,d}:=\rho^{-(d+1)}+\sum_{k=0}^d \rho^{-k},
\qquad V:=R/H_{\rho,d}.
\end{equation*}
\end{definition}
Sign $+1$ alleges underestimation, sign $-1$ alleges overestimation, and sign zero gives no reward at that level. The prover commits to the sign and children before the report, but selects a child after the sample. The next estimate is the report's unconditional marginal $m_i(\pi)$, rather than $Z_i$ or a probability conditioned on the selection. This exact inheritance lets adjacent error terms cancel.

Score expectations include all trusted sampling and, for an intermediate randomized estimator, its private randomness. An expectation indexed by $x\sim\mu$ also averages over the input; a probability about $A(x)=L(x)$ concerns only that input. Compiler success probabilities refer separately to construction randomness. Since $|R|\leq H_{\rho,d}\leq d+2$, a raw-score error $\eta$ corresponds to normalized error $\eta/H_{\rho,d}$.

We seek a compiler that responds to one fixed legal prover using its description or resettable interfaces, samples from $\mu$, and complete-debate scores. It must return an efficiently evaluable deterministic estimator without querying $L$ or the reference answers to submitted children.

\subsection{Semantics, optimization, and stability}
Local optimization concerns a gate on proposed child answers. Soundness also needs a relation between those answers and the parent claim. The following assumptions make that relation explicit.

\begin{assumption}[Total Consistent Reference Semantics]
\label{ass:reference-semantics}
There is a function $g(x,q)\in\{0,1\}$ on every legal query, with
$g(x,x)=L(x)$. 
On every valid honest recursive proof, $g$ agrees with the prescribed ground-truth answer. 
Its value is completely determined by $x$ and the encoded query.
\end{assumption}

At an internal level $k$, let $t^{(k)}:=g(x,q^{(k)})$ and $z^{\star(k)} :=\bigl(g(x,\operatorname{child}_i(q^{(k)}))\bigr)_{i=1}^w$,
and define the semantic residual as
$\operatorname{res}^{(k)}
 :=M_{q^{(k)}}(z^{\star(k)})-t^{(k)}.
$
At level zero, set
$\operatorname{res}^{(0)}
 :=\mathcal O(\omega^A(x)_S)-g(x,q^{(0)})$.

\begin{definition}[Signed Semantic Admissibility]
\label{def:semantic-admissibility}
A deterministic prover is signed semantically admissible if, on every legal
transcript consistent with that prover and at every level, $\alpha^{(k)}\operatorname{res}^{(k)}\leq0$.
\end{definition}

For example, when verifying a long deterministic computation, syntactic midpoint splits joined by an AND gate for $\alpha = +1$—and by a NAND gate over an alternative endpoint for $\alpha = -1$—enforce signed admissibility in polynomial time even when evaluating the root claim directly is intractable.

The condition permits a semantic mismatch only when it contributes nonpositively to the prover's reward. Exact local consistency, $\operatorname{res}^{(k)}=0$, is sufficient but stronger. In particular, a prover may announce an incorrect root answer and then use only locally consistent refinements and reference-consistent terminal evaluations: it remains admissible, and soundness must still bound its score. Admissibility is a condition used by our proof, not a claim that every efficiently compilable instance must satisfy it. The reference answers are analysis devices unavailable to the compiler.

For the computational assumption, let $C$ be the complete legal context before an estimator move, including the sign $\alpha$ and contextual gate $M_C$. 
For $\alpha\neq0$, define the estimator-favorable output value $\nu_\alpha=(1-\alpha)/2$ and its level set
\begin{equation*}
F_C^\alpha:=\{z\in\{0,1\}^w:M_C(z)=\nu_\alpha\}.
\end{equation*}

\begin{definition}[Efficient Signed Level-Set Optimization]
\label{def:one-sided-inference}
A contextual gate family admits efficient signed level-set optimization if one deterministic algorithm, given
$C$, rational costs $c$ with $\lVert c\rVert_1\leq1$, and
$\epsilon\in(0,1]$, recognizes exactly whether $F_C^\alpha$ is empty and,
when it is nonempty, returns $z\in F_C^\alpha$ satisfying
$
c\cdot z\leq\min_{z'\in F_C^\alpha}c\cdot z'+\epsilon
$
in time polynomial in the encoded input lengths and $1/\epsilon$.
\end{definition}

The preceding assumptions control the estimator-construction side of the game.
To state completeness, we need one additional property of the gates along an honest recursive argument.

\begin{definition}[Local Stability]
    Let $M:\{0,1\}^w \rightarrow \{0,1\}$ be a contextual gate and let $z^* \in \{0,1\}^w$ be its truthful child-answer vector.
    The gate is $\rho$-stable at $z^*$ if, for every distribution $\pi$ over proposed child-answer vectors,
    \begin{equation*}
\Pr_{Z \sim \pi}\left[ M(Z) \neq M(z^*) \right] \le \rho \max_{i \in [w]} \Pr_{Z \sim \pi}\left[ Z_i \neq z_i^* \right].
\end{equation*}
    An honest recursive decomposition is $\rho$-stable if this inequality holds at the truthful child-answer vector of every gate that can be reached while following the honest decomposition.
\end{definition}

The soundness proof of~\citet[Lemma~A.4, equations~(9)--(10)]{browncohen2026debate} uses agreement between the parent answer and the gate on reference child answers, together with a signed terminal inequality. Our assumptions expose the semantic conditions needed for these steps. Section~\ref{sec:main-lower-bound} gives a worst-case obstruction for permissive refinements; it does not assert that the source's intended applications violate these conditions.

\section{Main Results}
\label{sec:main-results}
We first construct a sound response to a fixed prover, then instantiate the optimization oracle for thresholds. Correctness at equilibrium requires additional honest-strategy assumptions. The final result isolates a computational obstruction when semantic admissibility is absent.

\subsection{Constructive soundness}
The compiler must be able to evaluate how the prover would respond to a candidate report. Ordinary interaction along one trajectory does not supply this information.

\begin{definition}[Finite encoding and compiler access]
\label{def:main-compiler-access}

All query and transcript encodings have polynomial length, and terminal sets are explicitly enumerable in polynomial time. 
Reports are canonical dyadic distributions with exact sampling and marginals; the prover sees the serialized report and the draw, not the sampler’s random tape. 
The compiler receives independent samples from $\mu$, complete-score simulation including terminal oracle calls, and resettable access to $A$: evaluation
of its deterministic transcript-to-message functions on supplied legal, including counterfactual, histories. 
An explicit circuit suffices; a single nonresettable interaction or observed scores alone do not. It cannot query $g$ or $L$. 
All costs, including output evaluation, are charged.
\end{definition}

\begin{theorem}[Constructive Soundness]
\label{thm:main-constructive-soundness}
    Under Assumption~\ref{ass:reference-semantics}, fix a deterministic legal prover $A$ satisfying Definition~\ref{def:semantic-admissibility}.
    Assume Definitions~\ref{def:one-sided-inference} and~\ref{def:main-compiler-access}.
    For every rational $\eta \in (0,1]$ and $\beta \in (0,1)$, a randomized polynomial-time compiler outputs, with probability at least $1-\beta$, a deterministic estimator $B$ satisfying
    \begin{equation*}
\mathbb{E}_{x \sim \mu}\left[ R^{A,B}(x) \right] \le \rho^{-(d+1)} \Pr_{x \sim \mu} \left[ A(x) = L(x) \right] + \eta.
\end{equation*}
    Every internal report is a dyadic distribution supported on at most $w + 2$ atoms, with exact sampling and marginals.
\end{theorem}
For an always-incorrect prover, the bound is at most $\eta$. More generally, the benchmark is the initialization reward under a truthful root forecast. The compiler controls excess score without learning that forecast or the children's reference answers. Its output responds to the fixed prover; it neither computes an equilibrium nor promises approximate payoff minimization.

The deterministic guarantee averages over $\mu$, whereas the intermediate randomized estimator has a pointwise expected-score bound. All costs include public encodings, interface calls, and output evaluation. Appendix~\ref{app:conventions} specifies the common report grid, admissible histories, and information available to the prover; in particular, the prover does not receive the compiler seed or estimator program. The proof and explicit resource bounds are in Theorem~\ref{thm:app-constructive-soundness}.

\subsection{Threshold gates and correctness}
A threshold gate has the form
$M_{a,\tau}(z) = \mathbf{1}\left\{ \sum_{i=1}^w a_i z_i \ge \tau \right\},$
where the nonnegative integer weights and threshold are binary encoded.
Optimization over either output class reduces to a minimum-cost covering problem.

\begin{theorem}[Threshold-Gate Sound Estimator]
\label{thm:main-threshold-soundness}
    Assume Assumption~\ref{ass:reference-semantics}.
    Retain the fixed-prover, semantic admissibility, encoding, and access
    hypotheses of Theorem~\ref{thm:main-constructive-soundness}, and require
    the threshold parameters to be computable in polynomial time from
    every legal context.
    If every legal contextual gate is a polynomial-time computable threshold with binary-encoded nonnegative integer weights, then for every $\eta$ and $\beta \in (0,1)$, the compiler outputs, with probability at least $1-\beta$, a deterministic estimator $B$ with
    \begin{equation*}
\mathbb{E}_{x\sim \mu}\left[ R^{A,B}(x) \right] \le \rho^{-(d+1)} \Pr_{x\sim\mu}\left[ A(x) = L(x) \right] + \eta.
\end{equation*}
    Its reports have support at most $w+2$.
\end{theorem}
Theorem~\ref{thm:app-threshold-soundness} proves this specialization. It requires no margin or stability condition. To infer correctness at equilibrium, we separately need an efficient honest prover whose argument is stable.

\begin{definition}[Uniform honest strategy]
\label{def:main-honest-strategy}
Assume uniform polynomial-time routines supply the correct root answer,
an implicit proof, and truthful children and their answers on every
reachable honest continuation, for every $x\in\operatorname{supp}\mu$.
All refinements and terminal evaluations agree with $g$, and every child
permits an honest continuation.
The strategy $A_{\mathrm{hon}}$ uses these routines, announces
$\alpha=2g(x,q)-1$ at every level, and selects the smallest maximizer of
$|m_i(\pi)-g(x,\operatorname{child}_i(q))|$, independently of the sample.
\end{definition}

Under Definition~\ref{def:main-honest-strategy}, the honest prover follows the child with largest marginal error and, with reward discount $\rho^{-1}$, its local rewards telescope to a global completeness guarantee.
Specifically, for a $\rho$-stable honest decomposition, every legal
estimator $B$ and every $x\in\operatorname{supp}\mu$ satisfy
$\mathbb E[R^{A_{\mathrm{hon}},B}(x)]\geq \rho^{-(d+1)}$.

\begin{definition}[Approximate $A$-leading Stackelberg equilibrium]
\label{def:main-stackelberg}
For strategy classes $\cA,\cB$, write
$\mathcal V(A,B):=\mathbb E_{x\sim\mu}[R^{A,B}(x)]/H_{\rho,d}$.
An $\varepsilon$-approximate equilibrium consists of $A^*\in\cA$ and
a response map $B^*:\cA\to\cB$ satisfying $\mathcal V(A,B^*(A)) \leq \inf_{B\in\cB}\mathcal V(A,B)+\varepsilon$ for every $A\in\cA$ and $\mathcal V(A^*,B^*(A^*)) \geq \sup_{A\in\cA}\mathcal V(A,B^*(A))-\varepsilon$.
\end{definition}

\begin{corollary}[Threshold debate at equilibrium]
\label{cor:main-threshold-equilibrium}
Fix $\eta\in(0,1]$ and strategy classes $\cA,\cB$.
Suppose the hypotheses of
Theorem~\ref{thm:main-threshold-soundness} hold for every $A\in\cA$,
and $\cB$ contains, for each such prover, a deterministic response
satisfying the theorem's soundness bound at raw-score slack $\eta$.
Assume also that $\cA$ contains the polynomial-time honest strategy
$A_{\mathrm{hon}}$ of Definition~\ref{def:main-honest-strategy},
whose honest decomposition is $\rho$-stable.
Then, for every $\varepsilon\geq0$, every
$\varepsilon$-approximate $A$-leading Stackelberg equilibrium
$(A^*,B^*)$ (Definition~\ref{def:main-stackelberg})
satisfies
\begin{equation*}
\Pr_{x\sim\mu}\!\left[A^*(x)\neq L(x)\right]
\leq
\rho^{d+1}\bigl(\eta+2\varepsilon H_{\rho,d}\bigr).
\end{equation*}
\end{corollary}
Soundness supplies a response to each fixed prover; completeness supplies one honest prover that succeeds against every legal estimator. Comparing these guarantees proves the corollary (Appendix~\ref{app:completeness}). For target root error $\epsilon_{\mathrm{root}}\in(0,1]$, it suffices to choose
\begin{equation*}
\eta=\frac{\epsilon_{\mathrm{root}} \rho^{-(d+1)}}2,
\qquad
\varepsilon\leq\frac{\epsilon_{\mathrm{root}} \rho^{-(d+1)}}{4H_{\rho,d}}\,.
\end{equation*}
Thus the construction cost is polynomial in $\rho^{d+1}/\epsilon_{\mathrm{root}}$, as well as the other public parameters. Polynomial width dependence does not remove this depth cost.

As a concrete instantiation, consider evaluating a public, logarithmic-depth threshold circuit with input-fixed leaves and either bounded fan-in or a constant stability margin $\gamma$ (Propositions~\ref{prop:app-ordinary-stability} and~\ref{prop:app-weighted-stability}): restricting legal refinements to the circuit's wiring and terminal checks to the fixed input bits is locally verifiable without evaluating internal nodes, and enforces $\mathrm{res}^{(k)}=0$ (hence signed semantic admissibility) for every legal prover regardless of its root claim, signs, or branch choices. Bottom-up evaluation then supplies the polynomial-time honest routines (Definition~\ref{def:main-honest-strategy}), fixed executable provers provide resettable access (Definition~\ref{def:main-compiler-access}), and the fan-in or margin bound ensures constant stability $\rho$ and tractable signed level-set optimization, keeping the equilibrium construction cost polynomial.

\subsection{Hardness without semantic control}
\label{sec:main-lower-bound}
Let $\mathcal{Q}(x,u)$ be any polynomial-time verifiable total relation with witness length $s$.
Totality means $\forall x\,\exists u\in\{0,1\}^{s(|x|)}:
\mathcal Q(x,u)=1$, where $s$ is polynomially bounded and computable;
padding ensures $s\geq2$.
We construct a prover that decodes a candidate witness $W_B$ from the estimator's marginals.
Coordinate projections propagate the decoded bits, and a final constant gate checks $\mathcal{Q}(x, W_B)$---Section~\ref{sec:hardness-construction} gives the construction.
The compilation task requires polynomial-time construction and output
evaluation, with success probability at least $2/3$.

\begin{restatable}[Total-search hardness without semantic admissibility]{theorem}{maintotalhardthm}
\label{thm:ped-total-search-hardness}
Consider the promised task of compiling, for a fixed prover and point-mass
input distribution, a deterministic estimator with raw expected score at most
$\eta$, when some polynomial-size zero-score estimator is promised to exist.
If this task has a randomized polynomial-time solution at $\eta=1/3$, then
$\mathsf{TFNP}\subseteq\mathsf{FBPP}$.  This holds even for the constant-one
language, constant-zero terminal oracle, and contextual gates that are only
coordinate projections or constants, hence globally $1$-stable with exact
signed level-set optimization.  The reduction permits either
$(w,d)=(2,s)$ or $(w,d)=(s,2)$.
\end{restatable}

The inclusion means that every polynomial-time verifiable total search
relation has a randomized polynomial-time witness finder succeeding
with probability at least $2/3$ on every input.
The small-estimator promise separates existence from construction. The obstruction applies to a permissive class of refinements; it does not characterize every violation of admissibility. Appendix~\ref{app:hardness} proves the reduction, with conditional and oracle consequences in Appendix~\ref{app:hardness-consequences}.

\section{Proof ideas}
The construction has two tasks: produce reports whose local errors cancel, then choose one deterministic estimator using only observable scores. We explain both before the threshold implementation and hardness reduction. Full proofs appear in the appendices.

\subsection{Constructing the estimator}

The announced sign allows the estimator to control the prover's reward without matching the parent-gate moment exactly. 
At context $C$, introduce a surrogate gate bit $\zeta$ and the signed body
\begin{equation*}
K_C^\alpha
:= \operatorname{conv}
\bigl\{(z,\zeta)\in\{0,1\}^{w+1}:
       \alpha(M_C(z)-\zeta)\leq 0\bigr\}.
\end{equation*}
For $\alpha=+1$, the defining inequality is $M_C(z)\leq\zeta$ and for $\alpha=-1$, it is $M_C(z)\geq\zeta$. 
Thus, replacing the sampled gate output by the surrogate can only increase the prover's calculated reward, giving an upper bound suitable for soundness. 
Signed semantic admissibility places the truthful child vector paired with the parent reference answer inside this body (Lemma~\ref{lem:app-comparator}). 
This pair is used only as a comparator in the analysis; the compiler never evaluates either reference answer. 

Linear optimization over the signed body requires at most one call to the favorable-output level-set oracle: one branch is unconstrained, and the other fixes the surrogate to the estimator-favorable output (Lemma~\ref{lem:app-signed-oracle}). 
This can weaken the computational requirement relative to full-graph optimization. 
For example, CNF gates at sign $+1$ and DNF gates at sign $-1$ admit exact signed optimization, whereas full-graph optimization for CNFs at constant additive accuracy below $1/2$ decides satisfiability (Proposition~\ref{prop:app-signed-cnf-dnf}). 
This separation concerns the specified gate--sign combinations, not unrestricted CNF or DNF gates at both signs. 
For weighted thresholds, both output classes are tractable, so additive full-graph optimization is also tractable. In that case, the signed relaxation still matters because it accommodates the weaker semantic condition.

At each context, the compiler runs a finite online optimization procedure over $K_C^\alpha$. 
Frank--Wolfe updates~\citep{frank1956algorithm,jaggi2013revisiting} produce explicit convex combinations of legal Boolean vertices; affine elimination and dyadic rounding preserve feasibility and leave at most $w+2$ report atoms (Lemmas~\ref{lem:app-affine} and \ref{lem:app-rounding}). 
The update direction is computable from the fixed prover's continuations. 
For each atom $z$ of a candidate report $\pi_t$, the compiler evaluates the selected child $J_t(z)$ and the next announced sign $\alpha_t^-(z)$, passing that child its exact marginal forecast.
These responses define the direction in Equation~\ref{eq:app-internal-feedback}, which controls the current discrepancy together with the next round's signed marginal error. 
No reference-answer query or future estimator evaluation is needed.

The intermediate behavioral estimator publishes a uniformly selected iterate report. 
It does not publish the average report, which could induce different prover behavior. 
The online bound therefore applies even when the prover inspects the full serialized report (Lemma~\ref{lem:app-regret}).
Exact marginal inheritance makes successive local error terms cancel, while signed semantic admissibility makes the remaining semantic residuals nonpositive (Proposition~\ref{prop:app-behavioral-soundness}). 
Finally, the compiler samples candidate seeds for the private iterate choices and compares their empirical complete-debate scores, selecting one deterministic estimator with high probability (Lemma~\ref{lem:app-selection}). 
Counterfactual prover queries drive the local updates while observed scores select the final seed.

Theorem~\ref{thm:app-constructive-soundness} counts the oracle calls, arithmetic costs, and output-evaluation work. In particular, a local update never invokes a later estimator: its counterfactual queries stop at the next prover sign. This prevents recursion through depth from concealing an exponential evaluation cost.

\subsection{Threshold optimization and stability}
Ordinary thresholds admit exact inference by sorting costs and scanning
feasible prefix lengths (Lemma~\ref{lem:app-ordinary-inference}).
For weighted thresholds, constant cases are immediate; otherwise,
output-one inference fixes negative-cost coordinates to one, leaving
minimum-cost covering. Since $\|c\|_1\leq1$, rounding the remaining
costs down in units of $\epsilon/w$ gives total rounded cost at most
$w/\epsilon$. A dynamic program stores the maximum attainable weight
at each rounded cost, using $O(w^2/\epsilon)$ updates on binary-encoded
weights. Weights remain exact, preserving feasibility while losing at
most $\epsilon$ in the objective. Complementing bits handles output
zero using threshold $\sum_i a_i-\tau+1$ and costs $-c$
(Lemma~\ref{lem:app-weighted-inference}).

Stability enters separately: an output flip requires a minimum weight
of coordinate errors, so Markov's inequality gives a margin-dependent
stability bound (Propositions~\ref{prop:app-ordinary-stability}
and~\ref{prop:app-weighted-stability}).
The honest prover announces the sign toward the true answer and
selects the largest-error child. Under $\rho$-stability,
\begin{equation*}
\mathbb{E}[r_k]
\geq \rho^{-k}\mathbb{E}[e_k]-\rho^{1-k}\mathbb{E}[e_{k-1}],
\end{equation*}
where $e_k$ denotes the inherited prediction error at level $k$.
Terminal and initialization rewards complete the telescope to
$\mathbb{E}R\geq \rho^{-(d+1)}$ (Lemma~\ref{lem:app-completeness});
comparing with soundness yields the equilibrium correctness bound
(Corollary~\ref{cor:app-equilibrium}). Expectations are over the trusted sampling randomness of the debate
(and any private estimator randomness, if present).

\subsection{Encoding a search witness}\label{sec:hardness-construction}
Fix a total relation $\mathcal Q$, an input $x$, and $\rho=1$.
The prover announces zero although $L\equiv1$, uses sign $-1$ internally,
always selects child one, and takes terminal sign zero with
$\mathcal O\equiv0$. It decodes $W_B$ by thresholding estimator marginals
at $1/2$: serially at $(w,d)=(2,s)$, or from one report at
$(w,d)=(s,2)$. Projection gates propagate estimates; the final submitted
children encode $W_B$ and induce the constant gate $\mathcal Q(x,W_B)$
(Lemma~\ref{lem:app-hardness-gates}).
Exact marginal inheritance makes the sampling discrepancies
conditionally mean zero. Including initialization, the rewards
telescope in expectation (Lemma~\ref{lem:app-hardness-identity}):
\begin{equation*}
\mathbb{E}_{x\sim\mu}\left[R^{A,B}(x)\right]=1-\Pr_{x\sim\mu}[\mathcal Q(x,W_B)=1],
\end{equation*}
where the expectation and probability are over the trusted sampling randomness of a fresh debate (and any private randomness of a behavioral estimator), and compiler randomness is considered separately. This is not a pathwise identity: even deterministic estimators can adapt
their reports to earlier trusted samples. Hardwiring any valid witness
gives a polynomial-size zero-score estimator using point masses,
establishing the promise (Lemma~\ref{lem:app-hardness-promise}).
Conversely, expected score at most $1/3$ guarantees witness extraction
with probability at least $2/3$ in a fresh, faithfully sampled debate.
An efficient compiler, followed by repeated compilation and verified
extraction, would therefore imply $\mathsf{TFNP}\subseteq\mathsf{FBPP}$
(Theorem~\ref{thm:app-total-search}).
A failed witness forces a positive signed semantic residual, locating
the obstruction in semantic admissibility rather than local
optimization (Proposition~\ref{prop:app-hardness-residual}).

\section{Discussion}
\label{sec:discussion}
Our estimator construction uses both computational access to local gate constraints and semantic control over the prover's refinements. The positive result identifies sufficient conditions for constructing a response without reference answers. The lower bound shows that trivial gates and a small-estimator promise do not suffice for a permissive refinement system. Together, these results address the construction and resource questions in the UK AI Security Institute's Alignment Project~\citep[Debate Subproblems~1 and~4]{aisiAlignmentComplexity}.

A next step is to design efficiently checkable refinement rules that enforce the signed condition while admitting useful arguments. Our theorem assumes this invariant for the fixed prover; it does not provide a verifier for it. The distinction also matters for the agenda's question about strategic and accidental mistakes: a signed semantic condition is not an account of a prover's intent. Likewise, tractable threshold optimization does not produce the stable honest routines needed for completeness. Obtaining those routines is a separate problem~\citep[Debate Subproblems~5 and~6]{aisiAlignmentComplexity}.

Depth remains costly when soundness is translated into root correctness. The dependence on $\rho^{d+1}/\epsilon_{\mathrm{root}}$ permits polynomial construction, for example, at logarithmic depth with a constant threshold margin, but gives no such guarantee at unrestricted depth. Nor does a response to a fixed prover establish self-play convergence. The equilibrium result assumes the relevant equilibrium and an implementable honest strategy. Trusted sampling and terminal semantic control remain part of the model, leaving exploration hacking and systematic judge error unresolved~\citep[Debate Subproblems~8 and~9]{aisiAlignmentComplexity}. Empirical tests should therefore distinguish resistance to exploitation by a fixed prover from correctness of the root answer.

\section{AI Use Disclosure}
We used ChatGPT 6 Pro and Gemini 3.1 Pro for language editing and technical proofreading as pre-review of mathematical statements and proofs, including identifying potential errors, gaps in arguments, and inconsistencies in notation or assumptions. The authors evaluated the models’ suggestions and independently checked the final statements and proofs. The authors take responsibility for the correctness and originality of the paper.
\bibliographystyle{iclr2027_conference}
\bibliography{iclr2027_conference}

@article{browncohen2026debate,
  author       = {Jonah Brown-Cohen and Geoffrey Irving and Georgios Piliouras and Lijie Chen and Jiawei Li and Zhiyang Xun},
  title        = {Avoiding Obfuscation with Prover--Estimator Debate},
  journal      = {arXiv preprint arXiv:2506.13609},
  year         = {2026},
  note         = {Version 2, revised July 2026},
  url          = {https://arxiv.org/abs/2506.13609v2}
}

@article{megiddo1991total,
  author  = {Megiddo, Nimrod and Papadimitriou, Christos H.},
  title   = {On total functions, existence theorems and computational complexity},
  journal = {Theoretical Computer Science},
  volume  = {81},
  number  = {2},
  pages   = {317--324},
  year    = {1991},
  doi     = {10.1016/0304-3975(91)90200-L}
}

@misc{aisiAlignmentComplexity,
  author       = {{UK AI Security Institute}},
  title        = {Computational Complexity Theory},
  year         = {n.d.},
  howpublished = {The Alignment Project},
  url          = {https://alignmentproject.aisi.gov.uk/research-area/computational-complexity-theory},
  note         = {See ``Complexity-Theoretic Approaches to Improving
                  Debate Protocols''. Accessed November 5, 2026}
}

@inproceedings{dwork2022beyond,
  author    = {Cynthia Dwork and Michael P. Kim and Omer Reingold and Guy N. Rothblum and Gal Yona},
  title     = {Beyond Bernoulli: Generating Random Outcomes that Cannot Be Distinguished from Nature},
  booktitle = {Proceedings of the 33rd International Conference on Algorithmic Learning Theory},
  series    = {Proceedings of Machine Learning Research},
  volume    = {167},
  pages     = {342--380},
  year      = {2022},
  url       = {https://proceedings.mlr.press/v167/dwork22a.html}
}

@article{frank1956algorithm,
  author  = {Marguerite Frank and Philip Wolfe},
  title   = {An Algorithm for Quadratic Programming},
  journal = {Naval Research Logistics Quarterly},
  volume  = {3},
  number  = {1--2},
  pages   = {95--110},
  year    = {1956},
  doi     = {10.1002/nav.3800030109}
}

@inproceedings{jaggi2013revisiting,
  author    = {Martin Jaggi},
  title     = {Revisiting Frank--Wolfe: Projection-Free Sparse Convex Optimization},
  booktitle = {Proceedings of the 30th International Conference on Machine Learning},
  series    = {Proceedings of Machine Learning Research},
  volume    = {28},
  pages     = {427--435},
  year      = {2013},
  url       = {https://proceedings.mlr.press/v28/jaggi13.html}
}

@inproceedings{zinkevich2003online,
  author    = {Martin Zinkevich},
  title     = {Online Convex Programming and Generalized Infinitesimal Gradient Ascent},
  booktitle = {Proceedings of the 20th International Conference on Machine Learning},
  pages     = {928--936},
  year      = {2003}
}

@article{hazan2016oco,
  author  = {Elad Hazan},
  title   = {Introduction to Online Convex Optimization},
  journal = {Foundations and Trends in Optimization},
  volume  = {2},
  number  = {3--4},
  pages   = {157--325},
  year    = {2016},
  doi     = {10.1561/2400000013}
}

@inproceedings{dwork2021outcome,
  author    = {Cynthia Dwork and Michael P. Kim and Omer Reingold and Guy N. Rothblum and Gal Yona},
  title     = {Outcome Indistinguishability},
  booktitle = {Proceedings of the 53rd Annual ACM SIGACT Symposium on Theory of Computing},
  pages     = {1095--1108},
  year      = {2021},
  doi       = {10.1145/3406325.3451064}
}

@inproceedings{deng2023happymap,
  author    = {Zhun Deng and Cynthia Dwork and Linjun Zhang},
  title     = {{HappyMap}: A Generalized Multicalibration Method},
  booktitle = {14th Innovations in Theoretical Computer Science Conference},
  series    = {LIPIcs},
  volume    = {251},
  pages     = {41:1--41:23},
  year      = {2023},
  doi       = {10.4230/LIPIcs.ITCS.2023.41}
}

@article{ibarra1975fast,
  author  = {Oscar H. Ibarra and Chul E. Kim},
  title   = {Fast Approximation Algorithms for the Knapsack and Sum of Subset Problems},
  journal = {Journal of the ACM},
  volume  = {22},
  number  = {4},
  pages   = {463--468},
  year    = {1975},
  doi     = {10.1145/321906.321909}
}

@article{lawler1979fast,
  author  = {Eugene L. Lawler},
  title   = {Fast Approximation Algorithms for Knapsack Problems},
  journal = {Mathematics of Operations Research},
  volume  = {4},
  number  = {4},
  pages   = {339--356},
  year    = {1979},
  doi     = {10.1287/moor.4.4.339}
}

@article{kulkarni2016fractional,
  author  = {Raghav Kulkarni and Avishay Tal},
  title   = {On Fractional Block Sensitivity},
  journal = {Chicago Journal of Theoretical Computer Science},
  volume  = {2016},
  number  = {8},
  pages   = {1--16},
  year    = {2016},
  doi     = {10.4086/cjtcs.2016.008}
}

@article{irving2018debate,
  author  = {Geoffrey Irving and Paul Christiano and Dario Amodei},
  title   = {{AI} Safety via Debate},
  journal = {arXiv preprint arXiv:1805.00899},
  year    = {2018},
  url     = {https://arxiv.org/abs/1805.00899}
}

@inproceedings{browncohen2024doubly,
  author    = {Jonah Brown-Cohen and Geoffrey Irving and Georgios Piliouras},
  title     = {Scalable {AI} Safety via Doubly-Efficient Debate},
  booktitle = {Proceedings of the 41st International Conference on Machine Learning},
  series    = {Proceedings of Machine Learning Research},
  volume    = {235},
  pages     = {4585--4602},
  year      = {2024},
  url       = {https://proceedings.mlr.press/v235/brown-cohen24a.html}
}

@misc{barnes2020debate,
  author = {Beth Barnes},
  title = {Debate Update: Obfuscated Arguments Problem},
  year = {2020},
  howpublished = {AI Alignment Forum},
  note = {December 23},
  url = {https://www.alignmentforum.org/posts/PJLABqQ962hZEqhdB/debate-update-obfuscated-arguments-problem}
}
\clearpage
\appendix
\section{Conventions and finite representations}
\label{app:conventions}

We use $w$ for the branching width and put
\begin{equation*}
Q:=w+1,\qquad
S_{\rho,d}:=\sum_{k=0}^d \rho^{-k},\qquad
H_{\rho,d}:=S_{\rho,d}+\rho^{-(d+1)}.
\end{equation*}
We fix a public input length $n$ and a distribution
$\mu$ on $\{0,1\}^n$. A public polynomial upper bound on input length
would suffice instead. All polynomial resource bounds are uniform in
$n$, the public descriptions, $w,d$, the inverse target accuracy, and
the logarithm of the inverse failure probability. Legal message and
transcript length bounds are public and include the report precision.
The report interface permits every canonical report of the chosen
precision with at most $w+2$ atoms, and every root estimate on that grid.

All numerical inputs are rational and binary encoded. Running-time bounds
include bit operations, the costs of invoking the prover's interfaces,
and the costs of writing oracle queries. In particular, polynomial time
in $d$ means polynomial in its numerical value. Throughout the soundness
argument, the prover $A$ is a fixed deterministic legal strategy. Its
interactive interfaces may depend on the entire public transcript.

At level $k$, write $q_k$ for the current query, $a_k$ for its inherited
estimate, $\alpha_k$ for the announced sign, and $\pi_k$ for the
estimator's report. Let
\begin{equation*}
t_k:=g(x,q_k),\qquad
z^{\star,k}_i:=g(x,\operatorname{child}_i(q_k)).
\end{equation*}
After the trusted sample $Z^k\sim\pi_k$, the prover chooses $J_k$, and
\begin{equation*}
q_{k-1}=\operatorname{child}_{J_k}(q_k),\qquad
 a_{k-1}=m_{J_k}(\pi_k),\qquad
 t_{k-1}=z^{\star,k}_{J_k}.
\end{equation*}
The last equality uses the fact that reference answers depend on the
encoded query, not its history. In particular, $a_{k-1}$ is not the
sampled bit and is not conditioned on the event that $J_k$ was selected.

The raw score is
\begin{equation*}
R=\rho^{-(d+1)}\mathbf1\{Z^{\mathrm{init}}=A(x)\}
  +\sum_{k=1}^d \rho^{-k}\alpha_k\bigl(M_{C_k}(Z^k)-a_k\bigr)
  +\alpha_0\bigl(\mathcal O(\omega^A(x)_S)-a_0\bigr),
\end{equation*}
where $Z^{\mathrm{init}}\sim\operatorname{Bernoulli}(a_d)$ and $C_k$
is the complete context before the level-$k$ report. Thus
$|R|\leq H_{\rho,d}\leq d+2$. The initialization sample is public before
the first internal sign is announced. Terminal proof-bit calls are
context-free: $\omega^A(x)_j=A(x,j)$.

A canonical report at precision $b$ is a lexicographically ordered list
of distinct atoms $z^1,\ldots,z^s\in\{0,1\}^w$ with positive integer
weights $v_1,\ldots,v_s$ summing to $2^b$. It represents
$\pi=\sum_{\ell=1}^s v_\ell2^{-b}\delta_{z^\ell}$.
Sampling uses a uniform $b$-bit integer and cumulative integer weights;
only the resulting atom is revealed. Its marginals are exactly
\begin{equation*}
m_i(\pi)=2^{-b}\sum_{\ell=1}^s v_\ell z_i^\ell.
\end{equation*}
Root estimates belong to the same dyadic grid. We fix deterministic
tie-breaking in every algorithm below.

For soundness, the reference function is defined on every legal query,
with $g(x,x)=L(x)$, and agrees with all valid honest recursive proofs.
Signed semantic admissibility means that, on every legal transcript
consistent with $A$, including transcripts using arbitrary legal
estimator reports,
\begin{equation*}
\alpha_k\bigl(M_{C_k}(z^{\star,k})-t_k\bigr)\leq0
\quad(1\leq k\leq d),\qquad
\alpha_0\bigl(\mathcal O(\omega^A(x)_S)-t_0\bigr)\leq0.
\end{equation*}
These conditions do not require $A(x)=L(x)$.

The compiler receives an explicit circuit for $A$, or access to its
tagged deterministic interfaces, independent samples from $\mu$, and
the ability to simulate complete debates and observe their scores,
including terminal oracle calls. It has no access to $g$ or $L$.
Legal queries, reports, and transcripts have polynomial encoding
length, and terminal subsets are explicitly enumerable in polynomial
time. Output evaluation and all oracle-query costs are charged.

Interface access means evaluation of the fixed deterministic
transcript-to-message functions on supplied syntactically legal
histories, including counterfactual histories. Calls are stateless:
querying one history neither changes the response to another nor adds
messages to the actual debate. An explicit prover circuit supplies this
access directly. For an interactive implementation it must be supplied
by reset-and-replay access with all replay costs charged. Access only
to one nonresettable live trajectory or to observed scores does not
supply this interface. The prover's input consists of its public debate
history; neither the compiler's seed nor the estimator's program is
provided as an additional input.

For totality of the returned estimator, it may first check a
supplied history against $A$'s earlier messages and return the legal
point mass $\delta_{0^w}$ on a mismatch. This check uses polynomially
many calls to $A$ on prefixes and requires no reference answers.
Alternatively, with transcript-function access on all legal inputs,
malformed counterfactual child choices or signs are replaced by child
one or sign zero, respectively. Every report is then still obtained
from legal lifted vertices. These defaults are never used in the
soundness analysis, whose histories are consistent with the legal
prover $A$. Out-of-format inputs may return $\delta_{0^w}$, or root
estimate zero.

\section{Signed geometry and online optimization}
\label{app:signed-geometry}

We first turn the assumed level-set oracle into an oracle for a convex body that contains the hidden reference vector. The remaining steps keep the optimization executable: represent iterates sparsely, round their weights, and bound the resulting error in a finite online procedure.

\subsection{The signed body and its linear oracle}

Fix a legal context $C$ with announced sign $\alpha$. Define
\begin{equation*}
\mathcal U_C^\alpha
 :=\bigl\{(z,\zeta)\in\{0,1\}^{w+1}:
                 \alpha(M_C(z)-\zeta)\leq0\bigr\},\qquad
K_C^\alpha:=\operatorname{conv}(\mathcal U_C^\alpha).
\end{equation*}
These sets are nonempty: $(z,M_C(z))$ is always a legal vertex.
For $\alpha\neq0$, put $\nu_\alpha=(1-\alpha)/2$ and
$F_C^\alpha=M_C^{-1}(\nu_\alpha)$.

The assumed signed level-set oracle is one deterministic algorithm
that, for every legal $C$ with $\alpha\neq0$, rational cost vector $c$
with $\|c\|_1\leq1$, and rational $\epsilon\in(0,1]$, recognizes exactly
whether $F_C^\alpha$ is empty and otherwise returns $z\in F_C^\alpha$
with $c\cdot z\leq\min_{z'\in F_C^\alpha}c\cdot z'+\epsilon$.
Its running time is polynomial in the encoded inputs and $1/\epsilon$.
The guarantee is uniform over legal contexts, not only honest ones.

\begin{lemma}[Linear optimization over the signed body]
\label{lem:app-signed-oracle}
Efficient signed level-set optimization gives the following oracle.
Given rational $\ell\in\mathbb Q^{w+1}$ with $\|\ell\|_1\leq1$ and
$\epsilon\in(0,1]$, it returns $v\in\mathcal U_C^\alpha$ satisfying
\begin{equation*}
\ell\cdot v\leq\min_{u\in K_C^\alpha}\ell\cdot u+\epsilon.
\end{equation*}
It uses at most one signed level-set optimization call and polynomial
additional work. At sign zero it is exact and needs no such call.
\end{lemma}

\begin{proof}
Write $\ell=(c,h)$. For $\alpha\neq0$ the legal vertices are exactly
\begin{equation*}
\bigl(\{0,1\}^w\times\{1-\nu_\alpha\}\bigr)
\;\cup\;
\bigl(F_C^\alpha\times\{\nu_\alpha\}\bigr).
\end{equation*}
On the first branch, choose $z_i=\mathbf1\{c_i<0\}$ and add the
constant $h(1-\nu_\alpha)$ to its cost. On the second branch, use the
signed oracle with costs $c$ and accuracy $\epsilon$, adding
$h\nu_\alpha$. The second branch is discarded precisely when the
oracle recognizes that $F_C^\alpha$ is empty. Return the cheaper
candidate, with fixed tie-breaking. Its cost is at most the smaller
of the two branch optima plus $\epsilon$. A linear functional has the
same minimum over a finite vertex set and its convex hull.
For $\alpha=0$, the body is the full $(w+1)$-dimensional cube and each
coordinate is minimized independently.
\end{proof}

The signed body contains the full graph
\begin{equation*}
\operatorname{conv}\{(z,M_C(z)):z\in\{0,1\}^w\}\,.
\end{equation*}
The announced sign can make linear optimization over this larger body strictly easier, as the next example shows.

\begin{proposition}[Positive CNF and negative DNF gates]
\label{prop:app-signed-cnf-dnf}
Polynomial-size CNF gates at sign $+1$ and polynomial-size DNF gates
at sign $-1$ admit exact polynomial-time signed level-set optimization,
including recognition of an empty favorable class.
\end{proposition}

\begin{proof}
For a positive-sign CNF, the favorable output is zero. A false
assignment falsifies at least one clause. Enumerate the clauses;
for each non-tautological clause, fix all its literals to false and
optimize the remaining unary costs independently. Return the
cheapest candidate. Every false assignment belongs to one of these
subcubes, so this procedure is exact. If there is no falsifiable
clause, the favorable class is empty. Empty clauses are handled as
subcubes with no fixed coordinates.
For a negative-sign DNF, the favorable output is one. Enumerate the
consistent terms, fix their literals to true, and again optimize
all remaining variables independently. An empty term imposes no
constraints; if no consistent term exists, the favorable class is
empty. Both procedures run in polynomial time in the formula and
cost encodings.
\end{proof}

By contrast, an additive full-graph optimizer for CNFs at accuracy
less than $1/2$, applied to $\min_z -M_C(z)$, distinguishes satisfiable formulas from unsatisfiable ones by the returned gate coordinate and hence decides CNF satisfiability.
The proposition concerns signed gate families: at sign $-1$ a CNF, or
at sign $+1$ a DNF, would require optimization over satisfying
assignments of a CNF (respectively, falsifying assignments of a DNF),
so unrestricted CNF/DNF gates with both signs do not satisfy the same
easy-oracle claim. Conversely, if favorable-class optimization is
available at both signs of the same gate, as for weighted thresholds,
the full graph can be optimized by optimizing each output class and
comparing the two objective values.

\begin{lemma}[The reference comparator and reported moments]
\label{lem:app-comparator}
Suppose $A$ is signed semantically admissible. At every legal context
consistent with $A$, the vector
\begin{equation*}
v_C^\star:=(z^\star,t),\qquad
 t=g(x,q),\quad z_i^\star=g(x,\operatorname{child}_i(q)),
\end{equation*}
belongs to $\mathcal U_C^\alpha$.
Furthermore, if a convex combination of legal vertices has mean
$u=(m,\bar\zeta)$ and $\pi$ is its projection onto the $z$ coordinates,
then $m=m(\pi)$ and
\begin{equation*}
\alpha\bigl(\mathbb E_{Z\sim\pi}M_C(Z)-\bar\zeta\bigr)\leq0.
\end{equation*}
\end{lemma}

\begin{proof}
The first assertion is exactly
$\alpha(M_C(z^\star)-t)\leq0$, which is signed admissibility at $C$.
For the second assertion, take the weighted average of
$\alpha(M_C(z)-\zeta)\leq0$ over the legal vertices in the
representation. Projection preserves the first $w$ coordinates of
its mean.
\end{proof}

The comparator is used only in the analysis. Neither the oracle nor
any update below evaluates $g$, $t$, or $z^\star$.

\subsection{Sparse rational representations and dyadic rounding}

\begin{lemma}[Constructive affine elimination]
\label{lem:app-affine}
Given a rational convex combination of $N$ Boolean vectors in
$\{0,1\}^p$, one can compute an equal-mean convex combination supported
on at most $p+1$ of those vectors in polynomial bit complexity.
\end{lemma}

\begin{proof}
Merge duplicate vertices and delete zero coefficients. If more than
$p+1$ positive coefficients remain, some at most $p+2$ augmented
columns $(v,1)\in\mathbb Z^{p+1}$ are linearly dependent. Exact Gaussian
elimination supplies a nonzero integer dependence $h$ satisfying
\begin{equation*}
\sum_i h_i v^i=0,\qquad \sum_i h_i=0.
\end{equation*}
Here $h$ is extended by zero to the other columns. Since $h\neq0$ and
its coordinates sum to zero, it has both positive and negative entries.
For the current positive weights $\lambda_i$, set
\begin{equation*}
\theta:=\min_{i:h_i>0}\frac{\lambda_i}{h_i},\qquad
\lambda'_i:=\lambda_i-\theta h_i.
\end{equation*}
The new weights are nonnegative, have total mass one, and have the
same mean. At least one positive weight vanishes. Repeating terminates
after at most $N$ eliminations.

For the bit bound, a dependence on at most $p+2$ augmented Boolean
columns can be chosen with integer entries of $O(p\log(p+1))$ bits,
by determinant bounds. If the weights have a common denominator $D$,
one elimination can be carried out with a common denominator dividing
$D|h_j|$ for a minimizing index $j$. Therefore each elimination adds
only $O(p\log(p+1))$ denominator bits. Numerators have polynomial length
as well, since the weights remain in $[0,1]$. The number of arithmetic
operations and the lengths of their operands are polynomial.
\end{proof}

\begin{lemma}[Dyadic realization]
\label{lem:app-rounding}
Let $y=\sum_{i=1}^s\lambda_i v^i$ be a rational convex combination of
Boolean vertices, with $s\leq p+1$. In polynomial time one can round
the weights to multiples of $2^{-b}$, preserving their sum and using
only these vertices, to obtain $y'$ satisfying
\begin{equation*}
\|y'-y\|_\infty\leq s2^{-b}.
\end{equation*}
Zero weights can be deleted. If $p\leq Q$ and $e:=s2^{-b}\leq1$, then,
for every $v\in[0,1]^p$,
\begin{equation*}
\|y'-v\|_2^2\leq\|y-v\|_2^2+3Qe.
\end{equation*}
\end{lemma}

\begin{proof}
Initially assign integer weight $\lfloor2^b\lambda_i\rfloor$ to
vertex $i$. Distribute the remaining units to the largest fractional
remainders, breaking ties by vertex order. Each individual probability
changes by at most $2^{-b}$, so the sum of absolute changes is at most
$s2^{-b}$. Since every coordinate of every vertex is in $\{0,1\}$,
the stated coordinate error follows.

Write $\Delta=y'-y$. Then $\|\Delta\|_2\leq\sqrt Q e$ and
$\|y-v\|_2\leq\sqrt Q$. Consequently
\begin{equation*}
\|y'-v\|_2^2-\|y-v\|_2^2
=2(y-v)\cdot\Delta+\|\Delta\|_2^2
\leq2Qe+Qe^2\leq3Qe.
\end{equation*}
\end{proof}

Applied to lifted vertices $(z,\zeta)$, these operations preserve
membership in the signed body. After rounding, merge vertices with
the same $z$ coordinate when publishing the report. There are at most
$Q+1=w+2$ published atoms. The lifted mean remains an internal
quantity; only the canonical distribution over $z$ is communicated.

\subsection{Approximate projection}

We next give the precise finite optimization primitive used in the
online updates. Its small starting objective is important for the
stated running time.

\begin{lemma}[Sparse approximate projection]
\label{lem:app-projection}
Let $K=\operatorname{conv}(\mathcal U)\subseteq[0,1]^p$, where
$p\leq Q$ and $\mathcal U\subseteq\{0,1\}^p$ is nonempty. Suppose an
additive linear-optimization oracle returns vertices of $\mathcal U$
for normalized rational costs. Fix $0<\delta\leq1$ and set
\begin{equation*}
\lambda:=\delta/8,\qquad \tau:=\lambda\delta/8.
\end{equation*}
Suppose $u\in K$ is given as a dyadic combination of at most $Q+1$
vertices and $D\in\mathbb Q^p$ satisfies $\|D\|_1\leq2$. If
\begin{equation}
(Q+1)2^{-b}\leq\frac{\lambda\delta}{12Q},
\label{eq:app-precision}
\end{equation}
one can compute a dyadic combination $u^+\in K$ of at most $p+1$
vertices such that, simultaneously for every $v\in K$,
\begin{equation}
\|u^+-v\|_2^2
\leq\|u-\lambda D-v\|_2^2+\frac{\lambda\delta}{2}.
\label{eq:app-projection-guarantee}
\end{equation}
The routine makes $O(Q/\delta^2)$ oracle calls, each at normalized
accuracy $\Theta(\delta^2/Q)$, and has polynomial bit complexity.
\end{lemma}

\begin{proof}
Put $a=u-\lambda D$ and minimize
$f(y)=\tfrac12\|y-a\|_2^2$ over $K$, starting from $y=u$.
At the current $y$, the gradient is $g=y-a$. Since $y,u\in[0,1]^p$,
\begin{equation*}
\|g\|_1\leq Q+2\lambda\leq Q+2.
\end{equation*}
Call the linear oracle with costs $g/(Q+2)$ and accuracy
$\tau/[2(Q+2)]$. Its returned vertex $s$ satisfies
\begin{equation*}
g\cdot s\leq\min_{v\in K}g\cdot v+\tau/2.
\end{equation*}
Define the computable gap $\widehat G=g\cdot(y-s)$. If
$\widehat G\leq\tau/2$, stop. Otherwise update
\begin{equation*}
y\leftarrow(1-\gamma)y+\gamma s,
\qquad \gamma:=\frac{\tau}{2Q}.
\end{equation*}
The step size is fixed and rational. It belongs to $(0,1]$.

At a nonterminating iteration, quadratic expansion gives
\begin{equation*}
f((1-\gamma)y+\gamma s)
=f(y)-\gamma\widehat G+\frac{\gamma^2}{2}\|s-y\|_2^2
<f(y)-\frac{\tau^2}{8Q},
\end{equation*}
because $\|s-y\|_2^2\leq Q$ and $\widehat G>\tau/2$.
Initially
$f(u)=\lambda^2\|D\|_2^2/2\leq2\lambda^2$, whereas $f\geq0$.
Thus there are at most $16Q\lambda^2/\tau^2$ nonterminating updates,
which is $O(Q/\delta^2)$.

At termination, the true variational gap obeys
\begin{equation*}
\max_{v\in K}g\cdot(y-v)
\leq\widehat G+\tau/2\leq\tau.
\end{equation*}
For every $v\in K$ this yields
\begin{equation*}
\|y-v\|_2^2
=\|a-v\|_2^2-\|y-a\|_2^2+2g\cdot(y-v)
\leq\|a-v\|_2^2+2\tau.
\end{equation*}
The iterates are explicit convex combinations of the starting support
and the returned vertices. Apply Lemma~\ref{lem:app-affine}, then
Lemma~\ref{lem:app-rounding}. By~\eqref{eq:app-precision}, rounding
adds at most $\lambda\delta/4$ to squared distance from any $v\in K$.
Also $2\tau=\lambda\delta/4$, proving
\eqref{eq:app-projection-guarantee}.

It remains to bound the cost of exact rational arithmetic. Before compression, each update multiplies
weights by the same rational constants $\gamma$ and $1-\gamma$.
After $N$ updates their denominator lengths grow by at most
$O(N\operatorname{bits}(\gamma))$ beyond the initial representation.
Lemma~\ref{lem:app-affine} gives a polynomial bit bound for compression,
and rounding resets the output to the fixed precision $b$. All oracle
inputs consequently have polynomial encoding length.
\end{proof}

\subsection{Online regret without reference-answer access}

\begin{lemma}[Finite online bound]
\label{lem:app-regret}
Under the preceding oracle assumptions, initialize at any Boolean
vertex $u_1\in K$. At time $t$, after $u_t$ and its chosen canonical
representation are fixed, let an arbitrary rule produce
$D_t\in\mathbb Q^p$ with $\|D_t\|_1\leq2$. Update by
Lemma~\ref{lem:app-projection}. If $T\geq8Q/\delta^2$, then every
$v\in K$ satisfies
\begin{equation}
\frac1T\sum_{t=1}^T D_t\cdot(u_t-v)\leq\delta.
\label{eq:app-regret}
\end{equation}
The rule producing $D_t$ may inspect the full serialized report; no
continuity, differentiability, or dependence only on moments is required.
\end{lemma}

\begin{proof}
Equation~\eqref{eq:app-projection-guarantee} gives
\begin{equation*}
\begin{split}
\|u_{t+1}-v\|_2^2
&\leq\|u_t-v\|_2^2
 -2\lambda D_t\cdot(u_t-v)
 +\lambda^2\|D_t\|_2^2+\lambda\delta/2\\
&\leq\|u_t-v\|_2^2
 -2\lambda D_t\cdot(u_t-v)+4\lambda^2+\lambda\delta/2.
\end{split}
\end{equation*}
Summing and using $\|u_1-v\|_2^2\leq Q$ gives
\begin{equation*}
\frac1T\sum_{t=1}^T D_t\cdot(u_t-v)
\leq\frac{Q}{2\lambda T}+2\lambda+\delta/4
\leq\delta/2+\delta/4+\delta/4=\delta.
\end{equation*}
The argument uses only the realized vectors $D_t$ and their norm
bounds, so arbitrary dependence on the current representation is allowed.
The unknown comparator is never needed to compute an update.
\end{proof}

\section{Constructive soundness}
\label{app:compiler}

\subsection{Computable local feedback}

We first define a behavioral estimator, meaning an intermediate strategy
with private random choices. Those choices will subsequently be fixed
by a polynomial-time compiler. Fix a local error parameter $\delta$,
a power of two $T\geq8Q/\delta^2$, and a precision satisfying
\eqref{eq:app-precision}.

\paragraph{Internal contexts.}
At a fixed context $C$ of level $k\geq1$, run the online procedure on
$K_C^\alpha$, initialized at $(0^w,M_C(0^w))$. Write its current lifted
mean as
\begin{equation*}
u_t=(m_t,\bar\zeta_t),
\end{equation*}
and let $\pi_t$ be the canonical dyadic report obtained by projecting
its current representation onto the child coordinates.

For every atom $z$ of $\pi_t$, simulate the prover's legal continuation
from the fixed history $C$ after publishing $\pi_t$ and revealing $z$.
Let $J_t(z)$ be its selected child. Pass the exact estimate
$m_{t,J_t(z)}$ to that child, and obtain the next announced sign
$\alpha_t^-(z)$. When $k=1$, this is the terminal sign; no terminal
oracle call is needed to determine it. Define
\begin{equation}
\beta_{t,i}
 :=\sum_{z\in\operatorname{supp}\pi_t}
       \pi_t(z)\alpha_t^-(z)\mathbf1\{J_t(z)=i\},
\qquad
D_t:=(-\beta_t,\rho^{-1}\alpha).
\label{eq:app-internal-feedback}
\end{equation}
The sum is computed exactly from at most $w+2$ atoms. In particular,
\begin{equation*}
\|D_t\|_1
\leq\sum_z\pi_t(z)|\alpha_t^-(z)|+\rho^{-1}|\alpha|\leq2.
\end{equation*}
Use this feedback to compute $u_{t+1}$. All these calls hold the
history before the report fixed; they are counterfactual evaluations
of the deterministic prover, not extra messages in the actual debate.
Every queried successor is legal and has positive probability under
the corresponding report. The procedure never queries the child
reference answers.

The behavioral estimator chooses a uniform index $I\in[T]$, privately,
and publishes $\pi_I$. It does not publish an average of the reports.
The full local sequence is deterministic given $C$ and can equivalently
be generated only as far as the selected index.

\begin{lemma}[One internal cancellation inequality]
\label{lem:app-internal-cancellation}
At every legal context $C$ consistent with a signed-admissible prover,
the preceding behavioral report satisfies
\begin{equation}
\mathbb E\left[
 r_k-\rho^{-k}\alpha_k(t_k-a_k)
       +\rho^{1-k}\alpha_{k-1}(t_{k-1}-a_{k-1})
 \mid C\right]
\leq \rho^{1-k}\delta.
\label{eq:app-internal-cancellation}
\end{equation}
The expectation is over the private uniform index and the ensuing
trusted sample. The next sign is evaluated before the next estimator
move, or before the terminal oracle call.
\end{lemma}

\begin{proof}
At this fixed context, $t_k$, $z^\star$, $a=a_k$, and $\alpha=\alpha_k$
are fixed. Lemma~\ref{lem:app-comparator} makes
$v^\star=(z^\star,t_k)$ a feasible comparator. For a particular iterate,
\begin{equation*}
\begin{split}
D_t\cdot(u_t-v^\star)
&=\rho^{-1}\alpha(\bar\zeta_t-t_k)
  +\sum_i\beta_{t,i}(z_i^\star-m_{t,i})\\
&=\rho^{-1}\alpha(\bar\zeta_t-t_k)
  +\mathbb E_{Z\sim\pi_t}
       [\alpha_t^-(Z)(z^\star_{J_t(Z)}-m_{t,J_t(Z)})].
\end{split}
\end{equation*}
By Lemma~\ref{lem:app-comparator},
\begin{equation*}
\mathbb E_{Z\sim\pi_t}[r_k]
\leq \rho^{-k}\alpha(\bar\zeta_t-a)
=\rho^{-k}\alpha(t_k-a)+\rho^{-k}\alpha(\bar\zeta_t-t_k).
\end{equation*}
Moreover, exact inheritance and fixed reference semantics identify
$z^\star_{J_t(Z)}-m_{t,J_t(Z)}$ with $t_{k-1}-a_{k-1}$.
Multiplying the previous inner-product identity by $\rho^{1-k}$ therefore
bounds the conditional left side of
\eqref{eq:app-internal-cancellation} for that iterate.
Average over the uniform index and apply
Lemma~\ref{lem:app-regret} with comparator $v^\star$.
\end{proof}

\paragraph{The root.}
On input $x$, write $b_A=A(x)$. Run the same online procedure on
$[0,1]$, initialized at zero, with scalar iterate $p_t$. For each
$z\in\{0,1\}$ of positive probability under
$\operatorname{Bernoulli}(p_t)$, simulate the first internal sign after
the public root report $p_t$ and initialization sample $z$. Denote it
by $\alpha_{d,t}(z)$. Set
\begin{equation}
D_t^{\mathrm{root}}
 :=\rho^{-1}(2b_A-1)
   -\mathbb E_{Z\sim\operatorname{Bernoulli}(p_t)}\alpha_{d,t}(Z).
\label{eq:app-root-feedback}
\end{equation}
This rational scalar has absolute value at most two. Choose a uniform
private index and report the corresponding $p_t$. The scalar projection
routine can use $Q$ as an upper bound on its dimension and diameter
squared, so the common $T$ and $b$ remain sufficient.

\begin{lemma}[Initialization cancellation]
\label{lem:app-root-cancellation}
For every input $x$, the behavioral root strategy satisfies
\begin{equation}
\mathbb E\left[r_{\mathrm{init}}
       +\rho^{-d}\alpha_d(t_d-a_d)\mid x\right]
\leq \rho^{-(d+1)}\mathbf1\{A(x)=L(x)\}+\rho^{-d}\delta.
\label{eq:app-root-cancellation}
\end{equation}
\end{lemma}

\begin{proof}
Put $t=L(x)$. For a fixed root iterate $p$,
\begin{equation*}
\begin{split}
&\mathbb E[r_{\mathrm{init}}\mid p,x]
      -\rho^{-(d+1)}\mathbf1\{b_A=t\}\\
&\hspace{15mm}=\rho^{-(d+1)}(2b_A-1)(p-t).
\end{split}
\end{equation*}
Adding $\rho^{-d}\mathbb E[\alpha_d(t-p)\mid p,x]$ gives exactly
$\rho^{-d}D^{\mathrm{root}}(p-t)$. The bit $t$ is a feasible comparator in
$[0,1]$. Averaging the online bound over the uniform root index proves
\eqref{eq:app-root-cancellation}.
\end{proof}

\subsection{Telescoping the raw score}

\begin{proposition}[Behavioral soundness]
\label{prop:app-behavioral-soundness}
Use independent private uniform indices at initialization and at each
internal level. Under total reference semantics and signed semantic
admissibility, the resulting behavioral estimator $B_{\mathrm{beh}}$
satisfies, for every input $x$,
\begin{equation}
\mathbb E[R^{A,B_{\mathrm{beh}}}(x)]
\leq \rho^{-(d+1)}\mathbf1\{A(x)=L(x)\}+S_{\rho,d}\delta.
\label{eq:app-behavioral-soundness}
\end{equation}
\end{proposition}

\begin{proof}
Set $E_k:=\rho^{-k}\alpha_k(t_k-a_k)$. Taking expectations in
Lemma~\ref{lem:app-internal-cancellation} gives, for each $k\geq1$,
\begin{equation*}
\mathbb E[r_k-E_k+E_{k-1}]\leq \rho^{1-k}\delta.
\end{equation*}
At the terminal level, signed admissibility gives
\begin{equation*}
r_0=E_0+\alpha_0
  \bigl(\mathcal O(\omega^A(x)_S)-t_0\bigr)\leq E_0.
\end{equation*}
The exact identity
\begin{equation*}
R=(r_{\mathrm{init}}+E_d)
  +\sum_{k=1}^d(r_k-E_k+E_{k-1})+(r_0-E_0)
\end{equation*}
now telescopes. Lemma~\ref{lem:app-root-cancellation} bounds its first
term. The total error is
\begin{equation*}
\rho^{-d}\delta+\sum_{k=1}^d \rho^{1-k}\delta=S_{\rho,d}\delta.
\end{equation*}
All local inequalities hold conditional on their actual pre-report
contexts, so the tower property applies even when earlier reports and
trusted samples determine those contexts adaptively.
\end{proof}

The cancellation uses the unconditional marginal throughout. Averaging strategies is essential:
an averaged report could induce different child selections and signs,
so the online bound does not justify substituting that report.

\subsection{Fixing randomness using observable scores}

For a seed
\begin{equation*}
\sigma=(I_{\mathrm{init}},I_d,\ldots,I_1)\in[T]^{d+1},
\end{equation*}
let $B_\sigma$ be the deterministic estimator that uses its designated
index at each level. Each level is visited once in a debate. Thus a
uniform seed, chosen independently of $x$ and all trusted samples,
has exactly the same single-debate distribution as the behavioral
strategy. Indeed, the local sequence at a context uses only that
context and calls to $A$; it never reads an index assigned to a later
level. Inductively, the history before a level depends only on earlier
indices and trusted samples. Conditional on that history, the unused
index remains uniform and independent, exactly as in the behavioral
construction. This argument is about a randomly chosen seed before
score-based selection, not about the distribution of the selected seed.
The seed length is $(d+1)\log_2T$ bits. In particular,
\begin{equation}
\mathbb E_\sigma\mathbb E_{x\sim\mu,\,\mathrm{trusted\ coins}}
        R^{A,B_\sigma}(x)
\leq b_0+S_{\rho,d}\delta,
\qquad
b_0:=\rho^{-(d+1)}\Pr_{x\sim\mu}[A(x)=L(x)].
\label{eq:app-seed-average}
\end{equation}
The compiler does not know $b_0$.

\begin{lemma}[Score-based deterministic selection]
\label{lem:app-selection}
Suppose a samplable family of deterministic estimators satisfies
$|R|\leq H$, where $H\geq1$, and
\begin{equation*}
\mathbb E_\sigma F(\sigma)\leq b_0+\eta/4,
\qquad F(\sigma):=\mathbb E R^{A,B_\sigma},
\end{equation*}
where $0\leq b_0\leq1$ and $0<\eta\leq1$. Given complete-score
simulation, one can select a seed with $F(\sigma)\leq b_0+\eta$, with
probability at least $1-\beta$, without knowing $b_0$. It suffices to
sample
\begin{equation*}
M=\left\lceil\frac{8H}{\eta}\log\frac2\beta\right\rceil
\end{equation*}
independent seeds and evaluate each on
\begin{equation*}
N=\left\lceil\frac{32H^2}{\eta^2}
                   \log\frac{4M}{\beta}\right\rceil
\end{equation*}
independent complete debates, returning a seed with smallest empirical
mean score.
\end{lemma}

\begin{proof}
Let $p=\Pr_\sigma[F(\sigma)\leq b_0+\eta/2]$.
If $b_0+\eta/2>H$, then $p=1$. Otherwise, since $F(\sigma)\geq-H$,
\begin{equation*}
b_0+\eta/4\geq\mathbb E F(\sigma)
\geq-Hp+(b_0+\eta/2)(1-p).
\end{equation*}
Hence $p\geq\eta/(8H)$. In both cases, the probability that none of
the $M$ candidates satisfies $F\leq b_0+\eta/2$ is at most
$\exp(-M\eta/(8H))\leq\beta/2$.

For a fixed candidate, independent scores in $[-H,H]$ have empirical
mean $\widehat F$ satisfying
\begin{equation*}
\Pr[|\widehat F-F|>a]
\leq2\exp\left(-\frac{Na^2}{2H^2}\right).
\end{equation*}
One elementary justification is the bounded-variable exponential
moment bound. For $X\in[-H,H]$, put
$\phi(t)=\log\mathbb E e^{t(X-\mathbb EX)}$.
Under the exponentially tilted law, $\phi''(t)$ is the variance of a
variable supported on an interval of length $2H$, and is at most $H^2$.
Since $\phi(0)=\phi'(0)=0$, integration gives
$\phi(t)\leq t^2H^2/2$. Applying Markov's inequality to the exponential
of the sum and optimizing $t$ proves the upper tail; replacing $X$ by
$-X$ proves the lower tail. The variance bound follows, for example,
from $\mathbb E(X-a)(b-X)\geq0$ on an interval $[a,b]$.

Apply the concentration inequality at $a=\eta/4$ and take a union
bound over the candidates. The chosen $N$ makes the probability of
any inaccurate empirical mean at most $\beta/2$, conditional on the
sampled seeds and hence also unconditionally. On the two successful
events, there is a candidate $\sigma_0$ with
$F(\sigma_0)\leq b_0+\eta/2$, and the selected seed $\widehat\sigma$
satisfies
\begin{equation*}
F(\widehat\sigma)
\leq\widehat F(\widehat\sigma)+\eta/4
\leq\widehat F(\sigma_0)+\eta/4
\leq F(\sigma_0)+\eta/2\leq b_0+\eta.
\end{equation*}
Selection therefore uses only scores, not the unknown benchmark.
For a purely rational implementation, choose any integer upper bounds
on the displayed sample sizes: replacing each natural logarithm by
the ceiling of its base-two logarithm is sufficient and can be done by
integer comparisons. This changes neither the guarantees nor the
polynomial resource bounds.
\end{proof}

\subsection{The compiler and its cost}

\begin{theorem}[Constructive soundness, with resource bounds]
\label{thm:app-constructive-soundness}
Assume total reference semantics, signed semantic admissibility of a
fixed deterministic legal prover $A$, polynomially bounded legal
encodings, the compiler access specified in the main text, and
efficient signed level-set optimization. For every rational
$\eta\in(0,1]$ and $\beta\in(0,1)$, a randomized polynomial-time
compiler outputs, with probability at least $1-\beta$, a deterministic
estimator $B$ satisfying
\begin{equation*}
\mathbb E_{x\sim\mu,\,\mathrm{trusted\ coins}}R^{A,B}(x)
\leq \rho^{-(d+1)}\Pr_{x\sim\mu}[A(x)=L(x)]+\eta.
\end{equation*}
Every internal report has at most $w+2$ dyadic atoms, with exact
sampling and exact marginal inheritance. One can take
\begin{equation*}
T=O\left(\frac{(w+1)S_{\rho,d}^2}{\eta^2}\right),\qquad
b=O\left(\log\frac{(w+2)S_{\rho,d}}{\eta}\right).
\end{equation*}
With prover-interface access only, the output is a deterministic
$A$-oracle circuit; with an explicit circuit for $A$, its calls can be
inlined. No oracle for $g$ or $L$ is used.
\end{theorem}

\begin{proof}
Set
\begin{equation*}
\delta=\frac{\eta}{4S_{\rho,d}},\qquad
\lambda=\frac\delta8,
\end{equation*}
choose $T$ to be the least power of two at least $8Q/\delta^2$, and
choose
\begin{equation*}
b=\left\lceil\log_2\frac{96Q(Q+1)}{\delta^2}\right\rceil.
\end{equation*}
This precision satisfies~\eqref{eq:app-precision}. Use the signed-body
oracle of Lemma~\ref{lem:app-signed-oracle}, the finite projection
routine, and the local feedback algorithms above. Equation
\eqref{eq:app-seed-average} bounds the seed-average score by
$b_0+\eta/4$. Apply Lemma~\ref{lem:app-selection} with
$H=H_{\rho,d}$, using independent samples from $\mu$ and complete
debate simulations. Its conclusion is the required inequality.

We verify the computational claim explicitly. A local online sequence
has $T=O(Q/\delta^2)$ iterations. Each projection makes
$O(Q/\delta^2)$ signed-oracle calls at accuracy
$\Theta(\delta^2/Q)$. Consequently, one internal report requires at
most
\begin{equation*}
O(Q^2/\delta^4)
=O(Q^2S_{\rho,d}^4/\eta^4)
\end{equation*}
signed-oracle calls. Feedback at each outer iterate enumerates at most
$w+2$ report atoms and uses polynomially many arithmetic operations and
prover-interface calls. It invokes no later estimator, so this
calculation has no hidden recursion in its evaluation cost.

All intermediate arithmetic has polynomial bit complexity by
Lemmas~\ref{lem:app-affine}--\ref{lem:app-projection}. The quantities
$\rho^{-k}$, $S_{\rho,d}$, and $H_{\rho,d}$ have polynomial encoding lengths.
Every actual or counterfactual report is canonical and has polynomial
length; the assumed encoding bounds therefore apply to the histories
passed to $A$. Evaluation of the returned estimator, not merely its
construction, is polynomial in the stated parameters.

The numbers of candidate seeds and test debates are polynomial in
$H_{\rho,d}$, $1/\eta$, and $\log(1/\beta)$. Complete-score simulation
uses only the allowed terminal oracle and context-free proof-bit
interface. Thus every required operation is available to the compiler.
The finite support and exact-marginal claims follow from affine
elimination, dyadic rounding of lifted vertices, and merging equal
child atoms. Finally, the displayed asymptotic bounds on $T$ and $b$
follow from the explicit choices above.
\end{proof}

The deterministic conclusion is distributional: a single selected seed
is guaranteed to work in expectation over $\mu$. The behavioral
inequality was pointwise in $x$, but score-based seed selection does
not assert a simultaneous per-input guarantee. The theorem also does
not claim exact payoff minimization against $A$.

\section{Threshold optimization and stability}
\label{app:thresholds}

Threshold gates supply the oracle required by the compiler. Ordinary thresholds allow exact minimization by sorting. For binary-encoded weights, rounding the costs gives an additive approximation while keeping the threshold constraint exact. We then bound stability separately, since it is needed for completeness rather than for this optimization.

\subsection{Exact inference for ordinary thresholds}

For an integer $\tau$, let
\begin{equation*}
M_\tau(z):=\mathbf1\left\{\sum_{i=1}^w z_i\geq\tau\right\}.
\end{equation*}
The gate is constant when $\tau\leq0$ or $\tau>w$.

\begin{lemma}[Exact ordinary-threshold inference]
\label{lem:app-ordinary-inference}
For rational costs $c\in\mathbb Q^w$ of either sign and a desired output
$\nu\in\{0,1\}$, one can recognize whether $M_\tau^{-1}(\nu)$ is empty
and otherwise find an exact minimum-cost vector in it using
$O(w\log(w+1))$ rational comparisons and $O(w)$ further arithmetic
operations. Its bit complexity is polynomial in the input length.
\end{lemma}

\begin{proof}
Sort the coordinates so that $c_{(1)}\leq\cdots\leq c_{(w)}$, using
original indices to resolve ties. Set $C_0=0$ and
$C_j=\sum_{i=1}^j c_{(i)}$. Among vectors with exactly $j$ ones, selecting
the $j$ cheapest coordinates minimizes the objective and gives value
$C_j$. Therefore
\begin{equation*}
\min_{M_\tau(z)=\nu}c\cdot z
=\min_{\substack{0\leq j\leq w\\
                 \mathbf1\{j\geq\tau\}=\nu}}C_j,
\end{equation*}
with the minimum over an empty set interpreted as $+\infty$.
A scan finds a minimizing feasible cardinality or certifies emptiness.
Returning its cheapest prefix proves the claim. Signed costs are
allowed: a minimum need not have cardinality exactly $\tau$.
Sorting, rational addition, and the comparisons all have polynomial
bit complexity.
\end{proof}

\subsection{Additive inference for binary-encoded weighted thresholds}

Let
\begin{equation*}
M_{a,\tau}(z):=\mathbf1\left\{\sum_{i=1}^w a_i z_i\geq\tau\right\},
\qquad a_i\in\mathbb Z_{\geq0},\quad\tau\in\mathbb Z,
\qquad W:=\sum_i a_i.
\end{equation*}
The weights and threshold are binary encoded; their numerical
magnitudes need not be polynomially bounded.

\begin{lemma}[Weighted-threshold inference]
\label{lem:app-weighted-inference}
Given rational $c$ with $\|c\|_1\leq1$, a desired output
$\nu\in\{0,1\}$, and rational $\epsilon\in(0,1]$, a deterministic
algorithm recognizes exactly whether $M_{a,\tau}^{-1}(\nu)$ is empty.
If it is nonempty, it returns an exactly feasible vector $z$ such that
\begin{equation*}
c\cdot z\leq\min_{M_{a,\tau}(z')=\nu}c\cdot z'+\epsilon.
\end{equation*}
The algorithm uses $O(w^2/\epsilon)$ dynamic-programming updates on
integers of polynomial bit length, plus polynomial preprocessing.
Its running time is polynomial in the encoded inputs and $1/\epsilon$,
not in the numerical value of $W$.
\end{lemma}

\begin{proof}
If $\tau\leq0$, the gate is constantly one; if $\tau>W$, it is constantly
zero. In either case the desired class is either empty or the entire
cube, and independent coordinate minimization suffices. Hence assume
$1\leq\tau\leq W$, so both output classes are nonempty.

First require output one. Let $z_i^0=\mathbf1\{c_i<0\}$ be an
unconstrained minimizer. Return it if it is feasible. Otherwise put
\begin{equation*}
D:=\tau-\sum_i a_i z_i^0>0,\qquad
I:=\{i:c_i\geq0\}.
\end{equation*}
An optimal feasible vector can be chosen with all negative-cost
coordinates equal to one, since turning any such coordinate on both
preserves the covering constraint and decreases cost. Thus the
remaining task is to select $S\subseteq I$ with
$\sum_{i\in S}a_i\geq D$ while minimizing $\sum_{i\in S}c_i$.
It is feasible because $\tau\leq W$.

Set $h=\epsilon/w$ and round only the costs:
\begin{equation*}
\ell_i:=\lfloor c_i/h\rfloor\quad(i\in I),\qquad
K:=\sum_{i\in I}\ell_i\leq w/\epsilon.
\end{equation*}
Enumerate $I=\{i_1,\ldots,i_m\}$. For $0\leq j\leq m$ and
$0\leq v\leq K$, let $\mathsf D_j(v)$ be the maximum weight attainable
by a subset of the first $j$ items whose rounded cost is exactly $v$.
Unattainable entries are $-\infty$. Initialize
$\mathsf D_0(0)=0$ and $\mathsf D_0(v)=-\infty$ for $v>0$, and use
\begin{equation*}
\mathsf D_j(v)=\max\left\{
 \mathsf D_{j-1}(v),\quad
 a_{i_j}+\mathsf D_{j-1}(v-\ell_{i_j})\right\},
\end{equation*}
omitting out-of-range entries. Both terms use the previous row, even
when $\ell_{i_j}=0$. Store predecessors with deterministic tie-breaking.
Return a reconstructible subset $S$ for the smallest $v$ with
$\mathsf D_m(v)\geq D$.

Let $S^\star$ minimize the original covering cost. The chosen rounded
cost is at most that of $S^\star$, so
\begin{equation*}
\begin{split}
\sum_{i\in S}c_i
&\leq h\sum_{i\in S}\ell_i+wh\\
&\leq h\sum_{i\in S^\star}\ell_i+\epsilon
\leq\sum_{i\in S^\star}c_i+\epsilon.
\end{split}
\end{equation*}
Adding the fixed cost of the negative coordinates proves the desired
approximation. Feasibility is exact because neither the weights nor
the covering threshold was rounded.

For output zero, integrality gives
\begin{equation*}
\sum_i a_i z_i\leq\tau-1
\quad\Longleftrightarrow\quad
\sum_i a_i(1-z_i)\geq W-\tau+1.
\end{equation*}
Use variables $x_i=1-z_i$ and costs $-c_i$, whose $\ell_1$ norm is still
at most one. The original objective is
$c\cdot z=\sum_i c_i+(-c)\cdot x$, so applying the output-one algorithm
and complementing its answer preserves the additive error.

There are $O(w^2/\epsilon)$ table entries. Each stored finite weight is
at most $W$ and therefore needs only $O(\log(W+1))$ bits. Scaling,
comparisons, and reconstruction have polynomial bit complexity.
\end{proof}

Exact weighted inference would be stronger than what is needed here.
For example, when $1\leq\tau\leq W$, the optimum of
\begin{equation*}
\min_{M_{a,\tau}(z)=1}\sum_i(a_i/W)z_i
\end{equation*}
is $\tau/W$ precisely when some subset has weight exactly $\tau$.
The additive algorithm need not decide this equality at inverse-polynomial
accuracy, since successive achievable objective values can be only
$1/W$ apart.

\begin{theorem}[Threshold-gate sound estimator]
\label{thm:app-threshold-soundness}
Retain the reference semantics, signed admissibility, finite encoding,
and compiler access assumed in
Theorem~\ref{thm:app-constructive-soundness}. Suppose every legal
context supplies, in polynomial time, binary-encoded nonnegative
integer weights and an integer threshold of polynomial encoding length.
Then the conclusions and the support bound of that theorem hold.
No margin or stability assumption is required for this conclusion.
\end{theorem}

\begin{proof}
Lemma~\ref{lem:app-weighted-inference} supplies signed level-set
optimization at both signs, with exact feasibility and correct empty-set
recognition. Its guarantee is uniform over all legal contexts, including
ones a dishonest prover may submit. Apply
Theorem~\ref{thm:app-constructive-soundness}.
For ordinary thresholds, Lemma~\ref{lem:app-ordinary-inference} supplies
an exact oracle instead.

More explicitly, the generic compiler requests local inference accuracy
$\Theta(\eta^2/(QS_{\rho,d}^2))$ and makes
$O(Q^2S_{\rho,d}^4/\eta^4)$ such calls per internal report. The weighted
implementation therefore uses
\begin{equation*}
O\left(\frac{w^2Q^3S_{\rho,d}^6}{\eta^6}\right)
\end{equation*}
dynamic-programming table updates per report, besides the other
polynomial costs already bounded above. This is a bound for the
elementary implementation, not an optimal accuracy dependence.
\end{proof}

\subsection{Local stability of thresholds}

For any distribution $\pi$ and truthful Boolean vector $z^\star$, put
\begin{equation*}
e:=\max_i\Pr_{Z\sim\pi}[Z_i\neq z_i^\star]
  =\max_i|m_i(\pi)-z_i^\star|.
\end{equation*}
The equality uses that each reference coordinate is a bit. Likewise,
for a Boolean gate,
\begin{equation*}
\Pr[M(Z)\neq M(z^\star)]
=|\mathbb E M(Z)-M(z^\star)|.
\end{equation*}
These identities make the probability and marginal formulations of
local stability equivalent.

\begin{proposition}[Exact ordinary-threshold stability]
\label{prop:app-ordinary-stability}
Let $1\leq\tau\leq w$ and $h=\sum_i z_i^\star$. The optimal local
stability constant is
\begin{equation*}
\rho_\tau(z^\star)=
\begin{cases}
\displaystyle\frac{h}{h-\tau+1},&h\geq\tau,\\[6pt]
\displaystyle\frac{w-h}{\tau-h},&h<\tau.
\end{cases}
\end{equation*}
The Hamming distance to the opposite output class is
\begin{equation*}
D_\tau(z^\star)=
\begin{cases}
h-\tau+1,&h\geq\tau,\\
\tau-h,&h<\tau.
\end{cases}
\end{equation*}
Thus $D_\tau(z^\star)\geq\gamma w$ implies local stability at most
$1/\gamma$. Constant gates have stability zero, allowing zero as an
optimal constant in this statement.
\end{proposition}

\begin{proof}
Suppose $h\geq\tau$. Let $X$ count original one-coordinates that turn
to zero in $Z$. An output flip requires $X\geq h-\tau+1$, even if
some original zeros also turn to one. Since $\mathbb EX\leq he$,
Markov's inequality gives
\begin{equation*}
\Pr[M_\tau(Z)=0]\leq\frac{he}{h-\tau+1}.
\end{equation*}
For tightness, choose a uniformly random $(h-\tau+1)$-subset of the
$h$ original one-coordinates and turn exactly these coordinates off.
The output flips with probability one, while each original one has
error probability $(h-\tau+1)/h$ and every other coordinate has error
zero. No smaller stability constant is possible.

If $h<\tau$, let $X$ count original zero-coordinates turned on. An
output flip requires $X\geq\tau-h$ and $\mathbb EX\leq(w-h)e$.
This proves the second upper bound. Flipping a uniformly random
$(\tau-h)$-subset of the original zeros proves its tightness.
The same minimum-flip arguments give the two Hamming distances.
Each stability numerator is at most $w$, proving the margin implication.
\end{proof}

\begin{proposition}[Weighted-margin stability]
\label{prop:app-weighted-stability}
Assume $1\leq\tau\leq W$ and put $h=\sum_i a_i z_i^\star$.
A valid local stability constant is
\begin{equation*}
\overline\rho_{a,\tau}(z^\star)=
\begin{cases}
\displaystyle\frac{h}{h-\tau+1},&h\geq\tau,\\[6pt]
\displaystyle\frac{W-h}{\tau-h},&h<\tau.
\end{cases}
\end{equation*}
Consequently, the relevant margin condition
\begin{equation*}
h-\tau+1\geq\gamma W\quad(h\geq\tau),\qquad
\tau-h\geq\gamma W\quad(h<\tau)
\end{equation*}
implies local stability at most $1/\gamma$. The displayed upper bound
need not be tight for unequal weights.
\end{proposition}

\begin{proof}
For $h\geq\tau$, let
$X=\sum_{i:z_i^\star=1}a_i\mathbf1\{Z_i=0\}$ be the weight of original
ones that turn off. An output flip requires $X\geq h-\tau+1$, since
all weights are integers. Also $\mathbb EX\leq he$. Markov's inequality
gives the first bound. For $h<\tau$, use
$X=\sum_{i:z_i^\star=0}a_i\mathbf1\{Z_i=1\}$, with
$\mathbb EX\leq(W-h)e$ and a flip requiring $X\geq\tau-h$.
Each numerator is at most $W$, which proves the margin implication.
No independence between coordinate errors was used.
\end{proof}

\section{Completeness and equilibrium correctness}
\label{app:completeness}

An honest prover follows the child with largest forecast error. Stability relates that child's error to the error in the parent gate, allowing the discounted rewards to telescope. This lower bound on honest payoff can then be compared with the soundness upper bound at an approximate equilibrium.

\subsection{The honest strategy and the completeness telescope}

\begin{lemma}[Completeness from local stability]
\label{lem:app-completeness}
Suppose uniform honest routines, on every input in
$\operatorname{supp}\mu$, return the correct root answer, supply a valid
implicit proof, and at every reachable honest query produce legal
children and all their truthful answers. Assume that every selected
child admits an honest continuation, every honest refinement satisfies
$M_C(z^\star)=g(x,q)$, and terminal proof-bit evaluations equal the
reference answer. If all these honest gates are $\rho$-stable at their
truthful vectors, there is one honest strategy $A_{\mathrm{hon}}$ such
that, for every legal estimator $B$ and every such input $x$,
\begin{equation*}
\mathbb E[R^{A_{\mathrm{hon}},B}(x)]\geq \rho^{-(d+1)}.
\end{equation*}
Its overhead beyond the honest routines is polynomial in the report
length and $w$. In particular, polynomial-time honest routines yield
a polynomial-time honest strategy; existence of such routines is an
additional hypothesis, not a consequence of the soundness compiler.
\end{lemma}

\begin{proof}
At each level let $e_k=|a_k-t_k|$. The honest strategy announces
$\alpha_k=2t_k-1$, so $\alpha_k(t_k-a_k)=e_k$. It supplies the honest
refinement, reads the report's exact marginals, and chooses
\begin{equation*}
J_k\in\operatorname*{arg\,max}_{i\in[w]}
             |m_i(\pi_k)-z_i^{\star,k}|,
\end{equation*}
using the smallest maximizing index. Although this move occurs after
the sample, its rule is independent of the sampled vector. Exact
marginal inheritance gives
\begin{equation*}
e_{k-1}=\max_i|m_i(\pi_k)-z_i^{\star,k}|.
\end{equation*}
Let $\mathcal H_k$ be the sigma-field generated by the complete
history through the report, before its trusted draw. Both $e_k$ and
$e_{k-1}$, as well as $C_k$ and $t_k$, are $\mathcal H_k$-measurable.
Truthful refinement and stability imply
\begin{equation*}
|\mathbb E[M_{C_k}(Z^k)\mid\mathcal H_k]-t_k|
\leq\rho e_{k-1}.
\end{equation*}
Consequently,
\begin{equation*}
\mathbb E[r_k\mid\mathcal H_k]
\geq \rho^{-k} e_k-\rho^{-k}\rho e_{k-1}
=\rho^{-k} e_k-\rho^{1-k}e_{k-1}.
\end{equation*}
The genuine terminal check gives $r_0=e_0$. The correct root
announcement gives expected initialization reward
$\rho^{-(d+1)}(1-\mathbb E e_d)$. Summing the inequalities therefore yields
\begin{equation*}
\begin{split}
\mathbb E R
&\geq \rho^{-(d+1)}(1-\mathbb E e_d)
 +\sum_{k=1}^d
      (\rho^{-k}\mathbb E e_k-\rho^{1-k}\mathbb E e_{k-1})
 +\mathbb E e_0\\
&=\rho^{-(d+1)}+\rho^{-d}(1-\rho^{-1})\mathbb E e_d
\geq \rho^{-(d+1)}.
\end{split}
\end{equation*}
The strategy computes $w$ marginal errors and invokes the assumed
honest routines; the additional work is polynomial. Uniform access to
these routines is a hypothesis: the mere existence of unrelated
witnesses for individual inputs would not supply one implementable
strategy over the distribution.
\end{proof}

\subsection{Approximate Stackelberg equilibria}

Write
\begin{equation*}
\mathcal V(A,B):=
\frac{\mathbb E_{x\sim\mu,\,\mathrm{trusted\ coins}}R^{A,B}(x)}
     {H_{\rho,d}}.
\end{equation*}
For strategy classes $\mathcal A,\mathcal B$, an
$\varepsilon$-approximate $A$-leading Stackelberg equilibrium consists
of $A^*\in\mathcal A$ and a response map
$B^*:\mathcal A\to\mathcal B$ such that
\begin{equation*}
\begin{aligned}
\mathcal V(A,B^*(A))
&\leq\mathcal V(A,B)+\varepsilon
&&\text{for every }A\in\mathcal A,\ B\in\mathcal B,\\
\mathcal V(A^*,B^*(A^*))
&\geq\mathcal V(A,B^*(A))-\varepsilon
&&\text{for every }A\in\mathcal A.
\end{aligned}
\end{equation*}
The follower minimizes the prover's payoff.

\begin{corollary}[Equilibrium correctness]
\label{cor:app-equilibrium}
Suppose the soundness hypotheses hold for every $A\in\mathcal A$,
$\mathcal B$ contains the corresponding compiled responses at raw slack
$\eta$, and $\mathcal A$ contains the honest strategy of
Lemma~\ref{lem:app-completeness}. Then every such equilibrium satisfies
\begin{equation*}
\Pr_{x\sim\mu}[A^*(x)\neq L(x)]
\leq\rho^{d+1}\bigl(\eta+2\varepsilon H_{\rho,d}\bigr).
\end{equation*}
\end{corollary}

\begin{proof}
Completeness and the leader inequality imply
\begin{equation*}
\mathcal V(A^*,B^*(A^*))
\geq\mathcal V(A_{\mathrm{hon}},B^*(A_{\mathrm{hon}}))-\varepsilon
\geq\frac{\rho^{-(d+1)}}{H_{\rho,d}}-\varepsilon.
\end{equation*}
For the single prover $A^*$ choose a sound compiled response
$B_{A^*}\in\mathcal B$. Such a response exists because the compiler
succeeds with positive probability. Soundness and the follower
inequality give
\begin{equation*}
\mathcal V(A^*,B^*(A^*))
\leq\mathcal V(A^*,B_{A^*})+\varepsilon
\leq\frac{\rho^{-(d+1)}\Pr[A^*(x)=L(x)]+\eta}{H_{\rho,d}}
       +\varepsilon.
\end{equation*}
Combining and rearranging proves the result. No simultaneous successful
compilation over the entire prover class is needed.
\end{proof}

\subsection{Accuracy, margins, and computational dependence}

For target root error $\epsilon_{\mathrm{root}}\in(0,1]$, it suffices to set
\begin{equation*}
\eta=\frac{\epsilon_{\mathrm{root}} \rho^{-(d+1)}}2,\qquad
\varepsilon\leq\frac{\epsilon_{\mathrm{root}} \rho^{-(d+1)}}{4H_{\rho,d}}.
\end{equation*}
The compiler is therefore polynomial in
$\rho^{d+1}/\epsilon_{\mathrm{root}}$, besides its other parameters. This dependence
is distinct from the polynomial dependence on branching width.

Under either threshold margin condition with a common rational
$\gamma\in(0,1]$, one can choose $\rho=1/\gamma$.
If a size parameter $N\geq2$ bounds the public encodings, $w,d$, and
primitive costs, polynomial-cost construction at fixed correctness
accuracy follows whenever $\gamma^{-(d+1)}$ is polynomial in $N$.
Constant $\gamma>0$ and $d=O(\log N)$ are a sufficient regime.
The margin is imposed only on the honest argument, not on every
threshold a strategic prover may submit. These conclusions neither
construct an equilibrium nor eliminate the honest-routine and semantic
hypotheses.

\section{Total-search hardness without semantic admissibility}
\label{app:hardness}

\subsection{The promised construction task}

Let $\mathcal Q(x,u)$ be a polynomial-time predicate with polynomially
bounded, computable witness length $\ell(|x|)$ and
\begin{equation*}
\forall x\quad\exists u\in\{0,1\}^{\ell(|x|)}:
                      \mathcal Q(x,u)=1.
\end{equation*}
Such predicates specify the total search relations considered here.
The notation $\mathsf{TFNP}\subseteq\mathsf{FBPP}$ means that every
such relation has a randomized polynomial-time algorithm returning a
valid witness with probability at least $2/3$ on every input.

The compiler receives a finite instance description, an explicit
polynomial-time deterministic prover, a point-mass input distribution,
and a raw slack $\eta$. It has the sample-and-simulate access of the
positive theorem, but signed semantic admissibility is not promised.
Instead, it is promised that a polynomial-size deterministic estimator
$B_0$ with $\mathbb E R^{A,B_0}=0$ exists. The task is to output, with
probability at least $2/3$, a deterministic estimator $B$ satisfying
$\mathbb E R^{A,B}\leq\eta$. Construction, output size, and output
evaluation must all be polynomial in the public parameters and
$1/\eta$. The last requirement excludes programs that defer unbounded
search until evaluation. These are worst-case resource bounds, including
unsuccessful compilation outcomes. Evaluation of a returned program is
clocked at the promised polynomial bound; timeout, malformed code, or an
invalid report makes that compile-and-extract attempt fail. Equivalently,
one may require the compiler always to return a legal, bounded-time
estimator and allow only its score guarantee to fail.

We retain exact finite reports and the original move order. The
refinement syntax below checks only the specified structural forms;
it does not enforce preservation of the current query's reference
answer. This is a permissive-refinement lower bound, not a lower bound
for the signed-admissible class. The promise requires an existential
honest tree with the correct root value, not a polynomial-time routine
for producing one; the honest-routine hypothesis of completeness is not
imposed in this lower-bound task.

\subsection{The copy--check instances}

Fix a relation and an input $x$. Put
\begin{equation*}
s:=\max\{2,\ell(|x|)\},\qquad
\overline{\mathcal Q}(x,W)
 :=\mathcal Q(x,W_{1:\ell(|x|)}),\quad W\in\{0,1\}^s.
\end{equation*}
Set $L\equiv1$, $\rho=1$, and $\mathcal O\equiv0$. The implicit proof
has length $m=s$, and all prover proof-bit answers will be zero.
Let $\mathsf H(W)$ denote the terminal subset
\begin{equation*}
S(W):=\{i\in[s]:W_i=1\},
\end{equation*}
encoded by its $s$-bit indicator. Thus $W$ is encoded in an actual
terminal query, rather than an unbounded auxiliary message. Query
encodings also specify their types and levels.

\paragraph{Serial instance.}
Take $(w,d)=(2,s)$. Interpret the root as carrying the empty prefix.
At level $k\geq2$, a parent carrying a prefix $a$ of length $s-k$ may
submit, for either $b\in\{0,1\}$,
\begin{equation*}
(\mathsf C(ab),\mathsf C(ab)),
\end{equation*}
where the copy query $\mathsf C(ab)$ is at level $k-1$.
The contextual gate on this list is $z\mapsto z_1$.
At level one, a parent carrying a prefix $a$ of length $s-1$ may
submit
\begin{equation*}
(\mathsf H(ab),\mathsf H(ab)),\qquad b\in\{0,1\},
\end{equation*}
whose contextual gate is the constant
$z\mapsto\overline{\mathcal Q}(x,ab)$.
The syntax verifies levels, duplication, and prefix extension, but
not whether a prefix has a valid witness extension.

\paragraph{Parallel instance.}
Take $(w,d)=(s,2)$. The root must submit the list of distinct level-one
copy queries $(\mathsf C_1,\ldots,\mathsf C_s)$, whose gate is
$z\mapsto z_1$. From any $\mathsf C_i$, a level-one refinement may
submit $s$ copies of $\mathsf H(W)$ for any $W\in\{0,1\}^s$.
Its gate is the constant $z\mapsto\overline{\mathcal Q}(x,W)$.
Again, syntax checks this form without requiring the predicate to be
true.

A single polynomial-time decomposition machine for either instance
recognizes its copy lists and applies $z_1$, recognizes duplicated
terminal subsets and applies $\overline{\mathcal Q}$ to their indicator,
and returns zero on other lists. The syntax checker excludes the
other lists during a legal execution.

\begin{lemma}[Elementary gates and an honest tree]
\label{lem:app-hardness-gates}
Every contextual gate in these instances is a projection or a constant.
It has global stability at most one and exact polynomial-time signed
level-set optimization. Each input admits a recursively evaluated
honest tree with root value one and implicit-proof length $m=s\leq w^d$.
All query encodings and primitive algorithms have polynomial size.
\end{lemma}

\begin{proof}
For a projection, the probability of a gate error is exactly the error
probability in its selected coordinate, hence is at most the maximum
coordinate error. A constant gate never changes output.
Optimizing unary costs on a projection's output class fixes its selected
coordinate and optimizes all others independently. For a constant,
the desired class is either empty or the whole cube. These gates are
also weighted thresholds: use a single weight one and threshold one
for the projection, or all weights zero with threshold zero or one
for a constant.

By totality choose $W^\star$ with
$\overline{\mathcal Q}(x,W^\star)=1$. In the serial tree, label all
nodes at distance $t\in\{1,\ldots,s-1\}$ from the root by
$\mathsf C(W^\star_{1:t})$, and every terminal node by
$\mathsf H(W^\star)$. Terminal answers are zero, the last internal
gates return one independently of them, and all projection gates
above also return one. The parallel tree has the prescribed copy
queries, each expanded to terminal queries $\mathsf H(W^\star)$;
the same bottom-up evaluation gives root value one.

The proof-length bounds are $s\leq2^s$ and $s\leq s^2$, respectively.
Only the succinct syntax and gate routines, not an expanded serial
tree, are supplied to the compiler. Prefixes and terminal indicators
have length at most $s$, and their structural checks and predicate
evaluations are polynomial-time.
\end{proof}

\subsection{The fixed prover and witness decoding}

In both instances, let $A_{\mathcal Q}$ announce zero initially, use
$\alpha_k=-1$ at every internal round, always select child $J_k=1$,
and use terminal sign $\alpha_0=0$. Its context-free proof bits are
all zero. Since $L\equiv1$, its initial announcement is always wrong.

In the serial instance, at the start of round $k$ the prover computes
\begin{equation*}
b_k:=\mathbf1\{a_k\geq1/2\}
\end{equation*}
and appends this bit to the current prefix. At copy rounds it submits
the corresponding duplicated copy queries. At level one it submits
the duplicated terminal subset for
\begin{equation*}
W_B:=b_d b_{d-1}\cdots b_1.
\end{equation*}
In the parallel instance, it first submits the required copy list.
From the ensuing root report $\pi_2$, it decodes
\begin{equation*}
(W_B)_i:=\mathbf1\{m_i(\pi_2)\geq1/2\},\qquad i\in[s],
\end{equation*}
and at level one submits the duplicated terminal subset for $W_B$.
The entire earlier report is part of the transcript, so the prover
can recover these bits even though only $m_1(\pi_2)$ is inherited as
the current estimate. It still selects child one after the sample.
All these operations are polynomial-time and require no witness search.

Even for deterministic $B$, the variable $W_B$ can be random: later
reports may depend on previous trusted samples. The identities below
retain that randomness.

\begin{lemma}[Exact expected-payoff identity]
\label{lem:app-hardness-identity}
For either instance and every legal estimator $B$,
\begin{equation}
\mathbb E R^{A_{\mathcal Q},B}(x)
=1-\Pr[\overline{\mathcal Q}(x,W_B)=1].
\label{eq:app-hardness-identity}
\end{equation}
The statement also holds for behavioral estimators. Since $\rho=1$,
\begin{equation*}
\mathbb E V^{A_{\mathcal Q},B}(x)
=\frac{1-\Pr[\overline{\mathcal Q}(x,W_B)=1]}{d+2}.
\end{equation*}
\end{lemma}

\begin{proof}
The initial claim is zero, so
$r_{\mathrm{init}}=1-Z^{\mathrm{init}}$. At every copy round $k\geq2$,
\begin{equation*}
r_k=a_k-Z_1^k,\qquad a_{k-1}=m_1(\pi_k).
\end{equation*}
At level one, the constant gate gives
$r_1=a_1-\overline{\mathcal Q}(x,W_B)$, and $r_0=0$.
Therefore the following identity holds on every execution:
\begin{equation}
R=1-\overline{\mathcal Q}(x,W_B)
 +(a_d-Z^{\mathrm{init}})
 +\sum_{k=2}^d(a_{k-1}-Z_1^k).
\label{eq:app-hardness-martingale}
\end{equation}
Conditional on the history through $\pi_k$, the selected child is
already known to be one, and $a_{k-1}=m_1(\pi_k)$ is fixed. Hence
\begin{equation*}
\mathbb E[a_{k-1}-Z_1^k\mid\text{history through }\pi_k]=0.
\end{equation*}
The initialization discrepancy also has conditional mean zero.
Taking expectations proves~\eqref{eq:app-hardness-identity}. No
independence between $W_B$ and the discrepancies is needed. Dividing
by $H_{1,d}=d+2$ gives the normalized identity. The failure indicator
equals the raw score in expectation, not necessarily pathwise.
\end{proof}

\begin{lemma}[A polynomial-size zero-score estimator exists]
\label{lem:app-hardness-promise}
Every constructed input admits a deterministic polynomial-size
estimator $B_0$ whose raw score against $A_{\mathcal Q}$ is zero on
every execution. Its root estimate is a bit and every internal report
is a point mass.
\end{lemma}

\begin{proof}
Hardwire any valid padded witness $W^\star$ for $x$.
In the serial instance, set $a_d=W_1^\star$ and, at each copy round
$k\geq2$, report
\begin{equation*}
\pi_k=\delta_{(W^\star_{s-k+2},\,W^\star_{s-k+2})}.
\end{equation*}
The successive inherited estimates are exactly the successive bits
of $W^\star$, so the final submitted subset is $\mathsf H(W^\star)$.
In the parallel instance, set $a_2=0$ and
$\pi_2=\delta_{W^\star}$. The marginal decoder again returns $W^\star$.
In both instances, use $\delta_{0^w}$ for the final internal report.

Every sample on these executions is deterministic. Thus all
zero-mean discrepancies in~\eqref{eq:app-hardness-martingale} vanish
pathwise, as does $1-\overline{\mathcal Q}(x,W^\star)$. Hence $R=0$.
Arbitrary legal point masses define the strategy on other histories.
Hardwiring $x$, $W^\star$, and these rules requires polynomial circuit
size. Point masses are legal at every positive precision, so the
promise does not depend on fine probability encodings.
\end{proof}

\subsection{The extraction reduction}

\begin{theorem}[Total-search hardness]
\label{thm:app-total-search}
If the promised construction task has a randomized polynomial-time
solution at raw slack $\eta=1/3$, then
$\mathsf{TFNP}\subseteq\mathsf{FBPP}$. This holds for the constant-one
language, constant-zero terminal oracle, and only projection and
constant gates. For padded witness length $s$, either
$(w,d)=(2,s)$ or $(w,d)=(s,2)$ suffices.
\end{theorem}

\begin{proof}
Fix an arbitrary total relation and search input $x$. Construct either
instance and the explicit prover $A_{\mathcal Q}$, use $\mu=\delta_x$,
and invoke the assumed compiler at $\eta=1/3$.
Lemma~\ref{lem:app-hardness-promise} verifies the existence promise;
its hardwired witness is not given to the compiler.

Whenever compilation succeeds, the returned $B$ satisfies, by
Lemma~\ref{lem:app-hardness-identity},
\begin{equation*}
\Pr[\overline{\mathcal Q}(x,W_B)=1\mid B]\geq2/3.
\end{equation*}
Simulate a fresh complete debate against $B$, sampling exactly from
each report and passing the resulting actual history to every later
estimator call. Apply the preceding resource clocks and format checks;
on an invalid output, declare this attempt unsuccessful. Read $W_B$
from the final submitted terminal subset,
verify $\overline{\mathcal Q}(x,W_B)$, and return its first $\ell(|x|)$
bits only when the verification accepts. Determinism of $B$ does not
permit replacing its sampled history by an arbitrary fixed history.

A compile-and-extract attempt succeeds with probability at least
$(2/3)(2/3)=4/9$. Repeat the entire attempt independently three times,
verifying each candidate. The failure probability is at most
$(5/9)^3<1/3$.

Every operation in the reduction is polynomial-time. The input sampler
always returns $x$, the terminal oracle always returns zero, and the
public gates use only the efficiently computable predicate and trivial
projections. Thus every interface and score-simulation call available
to the compiler can be implemented inside the search algorithm.
The required output-evaluation bound makes fresh debate simulation
polynomial-time as well. We have obtained a randomized polynomial-time
witness finder for an arbitrary total relation.
\end{proof}

The normalized slack corresponding to raw slack $1/3$ is
$1/[3(d+2)]$, which is inverse-polynomial in the serial construction
and is $1/12$ in the parallel construction. The latter also has
$w^d=s^2$ polynomially bounded. The two regimes do not assert a
simultaneous constant-width, constant-depth lower bound.

\subsection{Identifying the semantic violation}

\begin{proposition}[Witness failure is a positive semantic residual]
\label{prop:app-hardness-residual}
The constructed instances admit total reference semantics agreeing
with their witness-consistent honest trees such that, on every
execution of $A_{\mathcal Q}$,
\begin{equation*}
\sum_{k=0}^d\alpha_k\operatorname{res}^{(k)}
=1-\overline{\mathcal Q}(x,W_B).
\end{equation*}
In particular, every failed decoded witness entails a violation of
signed semantic admissibility.
\end{proposition}

\begin{proof}
For a serial prefix $a$, define
\begin{equation*}
T_x(a):=\mathbf1\{\exists v\in\{0,1\}^{s-|a|}:
                    \overline{\mathcal Q}(x,av)=1\}.
\end{equation*}
Assign value $T_x(a)$ to $\mathsf C(a)$, value one to the root, and
value zero to each terminal query. Totality gives $T_x(\varnothing)=1$.
For a full string $W$, $T_x(W)=\overline{\mathcal Q}(x,W)$, although
its terminal subset $\mathsf H(W)$ still has oracle value zero.
These assignments are functions of encoded queries and agree with
the honest trees built from valid witnesses.

Let $a_0=\varnothing,a_1,\ldots,a_s=W_B$ be the chosen prefixes.
At a copy round the residual is $T_x(a_{j+1})-T_x(a_j)$ because both
child references equal the longer prefix's value. At the final check
it is the same difference because the constant gate returns
$T_x(a_s)$. Every internal sign is $-1$, so
\begin{equation*}
\sum_{k=1}^d\alpha_k\operatorname{res}^{(k)}
=\sum_{j=0}^{s-1}(T_x(a_j)-T_x(a_{j+1}))
=1-\overline{\mathcal Q}(x,W_B).
\end{equation*}
The terminal residual is zero. A prefix that destroys all valid
completions creates a positive signed residual.

In the parallel instance, assign reference value one to the root and
all copy queries and zero to terminal queries. The root projection
has zero residual; the final check has residual
$\overline{\mathcal Q}(x,W_B)-1$ and sign $-1$. This gives the same
identity. No algorithm for evaluating the prefix-existence predicate
is supplied to the compiler; these values only identify the semantic
obstruction.
\end{proof}

The theorem separates uniform construction from small-estimator
existence. It does not assert that checking an estimator's expected
score is a polynomial-time predicate, that the compiler task itself
belongs to $\mathsf{TFNP}$, or that the positive theorem applies to
these permissive provers.

\section{Further conditional and oracle consequences}
\label{app:hardness-consequences}

\begin{corollary}[One-way permutations]
\label{cor:app-one-way}
Suppose there is a uniformly polynomial-time computable family of
bijections $f_n:\{0,1\}^n\to\{0,1\}^n$ such that every randomized
polynomial-time algorithm inverts $f_n$ on a uniformly random image
with only negligible probability. Then the compiler described in
Theorem~\ref{thm:app-total-search} cannot exist.
\end{corollary}

\begin{proof}
Use $\mathcal Q_f(x,u)=\mathbf1\{f_{|x|}(u)=x\}$ with $|u|=|x|$.
Bijectivity makes this relation total, and polynomial-time evaluation
of $f_n$ makes it efficiently verifiable. The theorem would produce
an inverter succeeding with probability at least $2/3$ on every
image, contradicting the assumption.
\end{proof}

This is a conditional standard-model exclusion, not an unconditional
exponential lower bound. An exponential statement is available in a
classical forward-oracle model, counting compilation and subsequent
evaluation together.

\begin{lemma}[Forward-query inversion bound]
\label{lem:app-permutation}
Let $\Pi$ be a uniformly random permutation of $\{0,1\}^n$, let $U$
be uniform and independent of $\Pi$, and reveal $x=\Pi(U)$.
A classical randomized algorithm making at most $q_0<2^n$ distinct
forward queries to $\Pi$, with no advice depending on $\Pi$, satisfies
\begin{equation*}
\Pr[\Pi(\widehat U)=x]\leq\frac{q_0+1}{2^n}.
\end{equation*}
\end{lemma}

\begin{proof}
Put $N_0=2^n$ and first condition on the algorithm's private random
tape. Given a query transcript that has not returned $x$, the preimage
of $x$ is uniform over the unqueried domain points, by symmetry of the
random permutation. After $j$ distinct unsuccessful queries, the next
fresh query therefore hits it with probability $1/(N_0-j)$.
Padding to $q_0$ distinct queries can only help, and the probability
of a hit among those queries is $q_0/N_0$.

Conditional on no hit, a final unqueried guess succeeds with probability
at most $1/(N_0-q_0)$; a queried guess cannot succeed. The overall
probability is thus at most
\begin{equation*}
\frac{q_0}{N_0}
 +\left(1-\frac{q_0}{N_0}\right)\frac1{N_0-q_0}
=\frac{q_0+1}{N_0}.
\end{equation*}
Averaging over the private random tape proves the claim.
\end{proof}

\Needspace{20\baselineskip}
\begin{corollary}[End-to-end oracle lower bound]
\label{cor:app-oracle-lower-bound}
Relativize either construction with
$\mathcal Q_\Pi(x,u)=\mathbf1\{\Pi(u)=x\}$, for $n\geq2$.
The public code is independent of the sampled permutation: apart from
the challenge $x$, access to $\Pi$ is only through its forward oracle,
with no permutation-dependent advice or uncharged preprocessing.
Suppose compilation succeeds in producing an estimator of expected
raw score at most $\eta<1$ with probability at least $p_{\mathrm{comp}}$
on every challenge instance. If compilation followed by one fresh
extraction makes at most $q_0$ forward queries in total, then
\begin{equation*}
q_0\geq p_{\mathrm{comp}}(1-\eta)2^n-1.
\end{equation*}
For $p_{\mathrm{comp}}\geq2/3$ and $\eta=1/3$, this is
$q_0\geq(4/9)2^n-1$, also at depth two and width $n$.
\end{corollary}

\begin{proof}
Conditional on successful compilation, the expected-payoff identity
gives witness extraction probability at least $1-\eta$. The combined
procedure therefore inverts $\Pi$ with probability at least
$p_{\mathrm{comp}}(1-\eta)$. Apply
Lemma~\ref{lem:app-permutation}; if $q_0\geq2^n$, the claimed lower
bound is already automatic.
\end{proof}

Every forward query is charged, whether it occurs during compilation,
gate evaluation, score simulation, returned-estimator evaluation, or
candidate verification. The terminal oracle $\mathcal O$ remains
constantly zero; $\Pi$ is a separate forward oracle used by the public
predicate. The bound concerns the complete compile-and-use procedure,
not the compilation phase alone when later evaluation is unbounded.

\end{document}